\documentclass[letterpaper]{article} 
\usepackage{aaai2027}  
\usepackage[hyphens]{url}  
\usepackage{graphicx} 
\usepackage{natbib}  
\usepackage{caption} 
\usepackage{amsmath}
\usepackage{amssymb}
\usepackage{amsthm}
\usepackage{algorithm}
\usepackage{algorithmic}
\usepackage{array}
\usepackage{booktabs}
\usepackage{enumitem}
\usepackage{multirow}
\usepackage{siunitx}

\newcommand{\method}{MUSS}

\newtheorem{theorem}{Theorem}

\title{MUSS: Multi-Attribute Unlearning for Safe and Scalable Drug Recommendation}
\author{
    Qingxiong Yi\textsuperscript{\rm 1},
    Yuyuan Li\textsuperscript{\rm 1}\corresponding,
    Xiaohua Feng\textsuperscript{\rm 2},
    Bowen Li\textsuperscript{\rm 1},\\
    Junlin Liu\textsuperscript{\rm 3},
    Xuyang Teng\textsuperscript{\rm 1},
    Yanchao Tan\textsuperscript{\rm 4},
    Qiang Zhao\textsuperscript{\rm 1}
}
\affiliations{
    \textsuperscript{\rm 1}School of Communication Engineering, Hangzhou Dianzi University, Hangzhou, China\\
    \textsuperscript{\rm 2}College of Artificial Intelligence, Zhejiang University, Hangzhou,China\\
    \textsuperscript{\rm 3}School of Software Technology, Zhejiang University, Hangzhou, China\\
    \textsuperscript{\rm 4}College of Computer and Data Science, Fuzhou University, Fuzhou, China\\
    24200515@hdu.edu.cn,
    y2li@hdu.edu.cn,
    fengxiaohua@zju.edu.cn,
    libowen@hdu.edu.cn,\\
    junlin@zju.edu.cn,
    tengxuyang@hdu.edu.cn,
    yctan@fzu.edu.cn,
    qzhao@hdu.edu.cn
}

\begin{document}

\maketitle

\begin{abstract}
Modern drug recommendation systems provide essential clinical support, but their reliance on sensitive Electronic Health Records (EHRs) introduces privacy risks that necessitate attribute unlearning.
Unlike traditional domains, medical applications require attribute unlearning to maintain exceptionally high recommendation performance, as any degradation in accuracy potentially leads to fatal clinical accidents.
This performance requirement is further complicated by the nature of EHR data, which contains multiple sensitive attributes that must be efficiently unlearned to ensure privacy.
Therefore, two fundamental challenges arise: i) \textbf{CH1}: how to maintain the high recommendation performance, thereby preventing medical accidents and ensuring patient safety,
and ii) \textbf{CH2}: how to achieve efficient multi-attribute unlearning, thereby scalably eliminating the privacy risks in EHR data.
To address these challenges, we propose \method{}, a Multi-attribute Unlearning framework for Safe and Scalable drug recommendation, consisting of two stages.
Stage I (\textit{Representation Decomposition}) applies a score-aligned decomposition to patient embeddings, restricting updates to an orthogonal residual component while bounding score perturbations to provide theoretical control over recommendation utility.
Stage II (\textit{Joint Defense}) constructs a multi-attribute-aware HSIC metric that captures the joint dependence between multiple attributes and patient embeddings, allowing us to reduce their collective inferability from patient embeddings in a single step, thereby achieving efficient multi-attribute unlearning.
Extensive experiments on two real-world datasets under this shared adapter protocol demonstrate the effectiveness of our framework.

\end{abstract}

\section{Introduction}\label{sec:intro}
Today, Electronic Health Records (EHRs) have become an integral part of modern~\cite{niu2024ehr,thao2024medfuse,johnson2018mimic, WANG2025graph, 10.24963/ijcai.2026/779}. The growing availability of clinical and drug data has spurred the development of drug recommendation models~\cite{zhao2024enhancing_depot,tang2024lamrec,zhang2017leap, zhang2026mcd4sr, zang2025mutual}. 
The typical model architecture comprises two primary modules (i.e., patient and drug representations), producing recommendations based on the compatibility scores derived from their embeddings~\cite{wu2022conditional_cognet,yang2023molerec,yang2021safedrug, du2024remasker}.

Due to the high representational capacity of these models, patient embeddings can inadvertently capture sensitive demographic attributes, such as gender and ethnicity, alongside clinically relevant patterns~\cite{niu2024ehr,kan2015multi}. 
This vulnerability exposes patients to Attribute Inference Attacks (AIA)~\cite{zhang2021graph,zhao2021feasibility}, posing serious privacy risks.
To counter this threat, attribute unlearning has emerged as a targeted defense that achieves class confusion within the embedding space to effectively suppress attribute information~\cite{feng2025raid,li2023making,feng2025plug,beigi2020privacy}.
This prevents attackers from accurately predicting patient attributes.

However, existing attribute unlearning methods share two key limitations in the context of drug recommendation. 
\textit{First, existing methods cannot provide theoretical control over how unlearning updates perturb recommendation performance}~\cite{yu2025lego,feng2025plug}. As shown in Figure~\ref{fig:motivation}, this concern is especially critical in drug recommendation, because \textbf{prediction accuracy directly impacts patient safety}~\cite{shang2019gamenet,yang2021safedrug}.
Specifically, current attribute unlearning approaches rely on various forms of regularization to indirectly mitigate performance degradation, e.g., $\ell_2$-norm penalties on embedding changes \cite{chen2024posttraining}, flooding-level compactness constraints \cite{feng2025plug}, and function-space regularization \cite{li2023making}. 
Although the shift from parameter-space to function-space constraints represents methodological progress, the fundamental limitation persists: the regularization coefficient must be manually tuned~\cite{li2023making}, and the resulting trade-off is inherently fragile, i.e, an overly loose coefficient permits excessive performance loss, whereas an overly tight one undermines the unlearning effect~\cite{yu2025lego}. 
\textit{Second, current approaches suffer from insufficient scalability when
extended to multi-attribute tasks}~\cite{escobedo2024simultaneous,yu2025lego,feng2025plug,zhang2024recommendation, du2021cert}. 
Current studies lack a thorough investigation into the relationship between patient embeddings and sensitive attributes, thus failing to provide an efficient solution for simultaneous multi-attribute unlearning. 
Instead, existing methods utilize diverse dependency measures such as mutual information or distributional distance merely as monolithic loss functions~\cite{li2025survey_unlearning,feng2025raid,chen2024posttraining, xu-etal-2025-videoeraser}.
Although LEGO~\cite{yu2025lego} focuses on multi-attribute unlearning, it does so by combining independent single-attribute unlearning procedures. 
This compromising design incurs substantial computational overhead as the number of target attributes increases, rather than providing an effective joint solution. 
Accordingly, we identify two principal challenges of exiting attribute unlearning approaches:

\begin{figure}[t]
    \centering
    \includegraphics[width=\columnwidth]{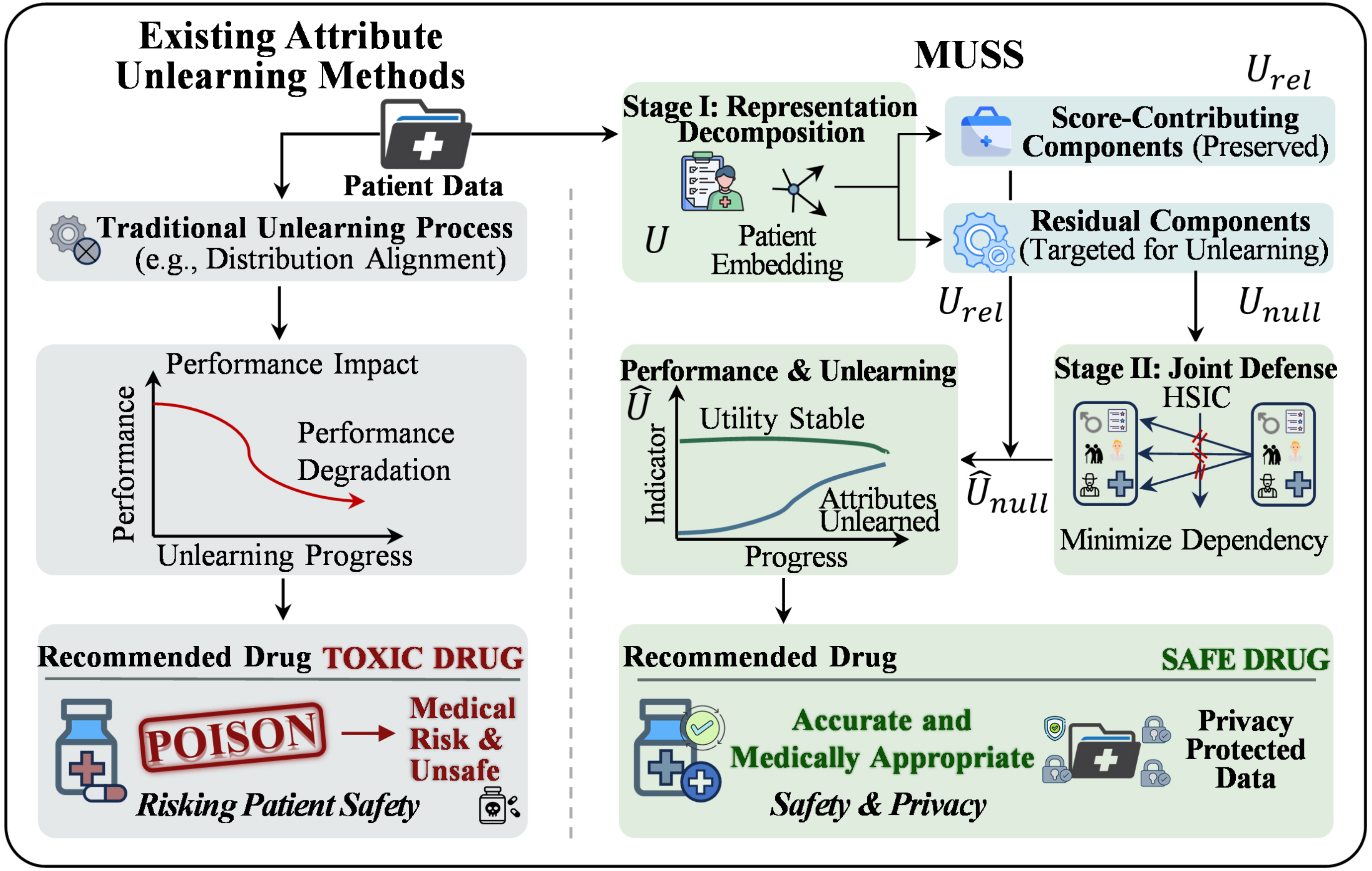}
    \caption{Comparison of existing attribute unlearning methods (left) and our proposed \method{} (right). A key limitation of existing attribute unlearning methods is their inability to preserve drug recommendation performance, which directly affects patient safety. \method{} addresses this issue through a novel decomposition-based approach.}
    \label{fig:motivation}
\end{figure}

\begin{itemize}[leftmargin=*]
    \item \textbf{CH1}: \textit{Performance-Privacy Conflict.} Existing attribute unlearning methods sacrifice recommendation accuracy for privacy, which is unacceptable in medical diagnosis. The challenge lies in unlearning sensitive information while preserving performance-critical features necessary to ensure patient safety.
    \item \textbf{CH2}: \textit{Scalability of Multi-Attribute Unlearning.} Existing unlearning techniques encounter computational bottlenecks as the number of attributes increases. Given the massive scale of EHRs, the challenge is to develop a strategy that maintains efficiency regardless of attribute complexity, avoiding the prohibitive overhead typical of current approaches.
\end{itemize}

To address these challenges, we propose the \textbf{M}ulti-attribute \textbf{U}nlearning framework for \textbf{S}afe and \textbf{S}calable Drug Recommendation (\method{}). It efficiently unlearns multiple sensitive attributes from patient embeddings while preserving recommendation utility. 
Specifically, \method{} comprises two stages: \textit{Representation Decomposition (Stage I)} and \textit{Joint Defense (Stage II)}. 
In Stage I, we decompose each patient embedding into a score-contributing component $\mathbf{u}_{\mathrm{rel}}$ and an orthogonal residual component $\mathbf{u}_{\mathrm{null}}$, freezing the former and updating only the latter. 
To support heterogeneous backbones, a lightweight dot-product adapter unifies their scoring spaces without modifying their internal architectures. 
This shared space enables Singular Value Decomposition (SVD)-based decomposition and a score-perturbation bound, providing theoretical control over recommendation utility and thereby addressing \textbf{CH1}. 
In Stage II, we develop a unified metric that integrates the joint information of multiple attributes to represent their collective inferability from patient embeddings.
Specifically, by leveraging the Hilbert–Schmidt Independence Criterion (HSIC) with task-specific kernels, we condense these complex dependencies into a single optimization objective. 
This effectively addresses \textbf{CH2} by replacing computationally expensive unlearning with a one-step process, significantly enhancing scalability.
Our main contributions are summarized as follows:

\begin{itemize}[leftmargin=*]
    \item \textit{Domain-Specific Challenges.} We analyze the limitations of existing attribute unlearning methods in the context of drug recommendation and identify two critical challenges: i) high-quality preservation of recommendation performance, and ii) the need for scalability in multi-attribute unlearning.
     \item \textit{Theoretically Controllable Performance Preservation.} For \textbf{CH1}, we confine unlearning to the low-energy tail of a unified scoring space, with a score-perturbation bound providing theoretical control over recommendation-utility degradation.
    \item \textit{Efficient Multi-Attribute Unlearning.} For \textbf{CH2}, we design a Joint Defense stage that enables simultaneous unlearning of multiple attributes through a single HSIC-based objective. This approach ensures high computational efficiency and scalability for large-scale EHR datasets.
    \item To validate the effectiveness of \method{}, we conduct extensive experiments on multiple benchmark medical datasets.
    The results demonstrate that \method{} achieves strong unlearning performance while provably preserving recommendation performance.
\end{itemize}

\section{Methodology}

\begin{figure*}[t]
    \centering
    \includegraphics[width=\linewidth]{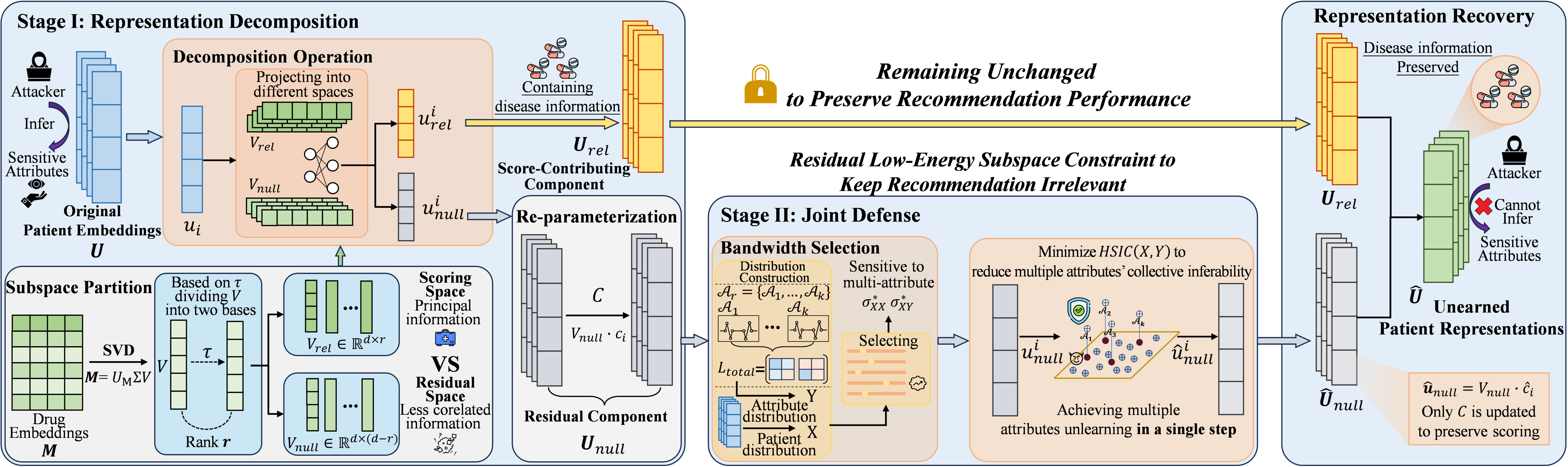}
    \caption{Overview of \method{}. The framework first decomposes patient embeddings into a score-contributing subspace and an orthognal residual space (stage I). Attribute unlearning is then performed only in the residual space through a HSIC-based unified metric in once optimization (stage II), enabling scalable multi-attribute unlearning while providing controllable performance preserving.}
    \label{fig:overview}
\end{figure*}

\subsection{Overview of Framework \method{}}
To simultaneously address the dual challenges of recommendation accuracy preservation (\textbf{CH1}) and multi-attribute privacy protection (\textbf{CH2}) in drug recommendation, we propose a decomposition-based framework named \method{}. 
As illustrated in Figure~\ref{fig:overview}, \method{} comprises two tightly coupled stages: \textit{Representation Decomposition} and \textit{Joint Defense}. 

\begin{itemize}[leftmargin=*]
    \item \textit{Stage I: Representation Decomposition for Performance Guarantee.}
    In the context of drug recommendation, the foundational requirement of \method{} is to address \textbf{CH1}. 
    We decouple the pre-trained patient embedding $\mathbf{u}$ into two orthogonal subspaces: a score-contributing component $\mathbf{u}_{\mathrm{rel}}$ and an orthogonal residual component $\mathbf{u}_{\mathrm{null}}$. 
    On the one hand, by strictly freezing $\mathbf{u}_{\mathrm{rel}}$ during unlearning, \method{} preserves the dominant score-contributing component of the patient representation.
    On the other hand, the residual space basis $\mathbf{V}_{\mathrm{null}}$ is extracted, and the corresponding residual embeddings $\mathbf{u}_{\mathrm{null}}$ are designated as the only modifiable parameters. 
    This design confines all subsequent unlearning updates to the low-energy tail of the drug scoring space. As established in Appendix D Theorem 1, the induced recommendation-score perturbation is bounded by the tail singular values and the magnitude of the residual update, providing a controllable performance-preserving strategy.
 
    \item \textit{Stage II: Joint Defense.} Operating exclusively on the residual embeddings $\mathbf{u}_{\mathrm{null}}$, Stage~II focuses on efficient multi-attribute unlearning in a single optimization step (\textbf{CH2}). Instead of iterative per-attribute unlearning, we optimize an HSIC-based metric that evaluates joint dependence over the full attribute set. By constructing a joint attribute distribution and selecting kernel bandwidths, \method{} captures non-linear multi-attribute correlations in one objective, enabling simultaneous unlearning.
    Finally, merging the updated residual component with the frozen $\mathbf{u}_{\mathrm{rel}}$ yields the sanitized representation $\mathbf{u}^{*}$, achieving scalable multi-attribute unlearning.
\end{itemize}

\subsection{Representation Decomposition}

To limit performance degradation during attribute unlearning, we propose a decomposition-based framework that systematically isolates the negative influence on recommendation performance. 
The goal of Stage~I is to decouple the patient embedding $\mathbf{u} \in \mathbb{R}^d$ into two orthogonal components: a score-contributing component $\mathbf{u}_{\mathrm{rel}}$ and an orthogonal residual component $\mathbf{u}_{\mathrm{null}}$. 
We denote the dot-product scoring paradigm induced by the dot-product adapter as $\mathcal{S}_{\mathrm{DP}}$, where $\mathcal{S}_{\mathrm{DP}}(\mathbf{U},\mathbf{M})=\mathbf{U}\mathbf{M}^{\top}=\mathbf{P}$ and $\hat{\mathbf{y}}=\sigma(\mathbf{P})$ row-wise. By restricting unlearning updates to $\mathbf{u}_{\mathrm{null}}$ under this adapter-induced paradigm, we control the resulting score changes.

\paragraph{Subspace Partitioning via SVD} Since the drug representation matrix $\mathbf{M} \in \mathbb{R}^{|\mathcal{M}| \times d}$ encapsulates the latent semantics of the recommendation space, we employ  SVD~\cite{koren2009matrix,golub2013matrix} to derive its principal orthogonal bases:
\begin{equation}
\mathbf{M} = \mathbf{U}_M \boldsymbol{\Sigma} \mathbf{V}^\top,
\label{eq:svd}
\end{equation}
where $\mathbf{U}_M \in \mathbb{R}^{|\mathcal{M}| \times d}$ denotes the left singular vectors (distinct from the patient embedding matrix $\mathbf{U}$), $\boldsymbol{\Sigma} \in \mathbb{R}^{d \times d}$ is a diagonal matrix of singular values, and $\mathbf{V} \in \mathbb{R}^{d \times d}$ denotes the right singular vectors~\cite{strang2012linear}.
To adaptively determine the subspace dimension, we introduce an energy threshold $\tau \in (0, 1]$. The optimal rank $r$ is defined as the minimum integer satisfying the cumulative energy ratio:
\begin{equation}
\frac{\sum_{j=1}^{r} \sigma_j^2}{\sum_{i=1}^{d} \sigma_i^2} \geq \tau.
\label{eq:energy_ratio}
\end{equation}
Based on $r$, we partition $\mathbf{V}$ into $\mathbf{V}_{\mathrm{rel}} \in \mathbb{R}^{d \times r}$ and $\mathbf{V}_{\mathrm{null}} \in \mathbb{R}^{d \times (d-r)}$. Under the $\mathcal{S}_{\mathrm{DP}}$, the two space bases separate the drug scoring space into a leading subspace associated with $\{\sigma_1,\ldots,\sigma_r\}$ and a residual subspace associated with the tail singular values $\{\sigma_{r+1},\ldots,\sigma_d\}$. The resulting score-perturbation bound is provided in Theorem 1 (Appendix D).
Here, $\mathbf{V}_{\mathrm{rel}}$ captures the principal components that are highly relevant to the recommendation task, while $\mathbf{V}_{\mathrm{null}}$ contains components that are less correlated with recommendation performance~\cite{trefethen2022numerical,demmel1997applied,eckart1936approximation}, such as noise or attribute-related information.
The patient embedding $\mathbf{u}$ is then projected as:
\begin{align}
\mathbf{u}_{\mathrm{rel}} &= \mathbf{V}_{\mathrm{rel}} \mathbf{V}_{\mathrm{rel}}^\top \mathbf{u}, 
\label{eq:u_rel}\\
\mathbf{u}_{\mathrm{null}} &= \mathbf{V}_{\mathrm{null}} \mathbf{V}_{\mathrm{null}}^\top \mathbf{u} = \mathbf{u} - \mathbf{u}_{\mathrm{rel}}.
\end{align}

\paragraph{Performance-Preserving Mechanism for Unlearning} 
To execute unlearning without perturbing the score-contributing component $\mathbf{u}_{\mathrm{rel}}$, we introduce a re-parameterization strategy for the residual component. For the $i$-th patient, rather than directly updating the $d$-dimensional embedding $\mathbf{u}_{\mathrm{null}}^{(i)}$, which requires computationally expensive orthogonal projections at each gradient step to prevent feature leakage, we define a lower-dimensional learnable coefficient vector $\mathbf{c}_i \in \mathbb{R}^{d-r}$. To prevent cold-start issues and ensure training stability, $\mathbf{c}_i$ is initialized via the original projection coordinates, i.e., $\mathbf{c}_i = \mathbf{V}_{\mathrm{null}}^\top \mathbf{u}^{(i)}$.
The optimized embedding is formulated as:
\begin{equation}
\hat{\mathbf{u}}^{(i)} = \mathbf{u}_{\mathrm{rel}}^{(i)} + \mathbf{V}_{\mathrm{null}} \mathbf{c}_i.
\label{eq:update u}
\end{equation}
We have $\text{span}(\mathbf{V}_{\mathrm{null}}) \perp \text{span}(\mathbf{V}_{\mathrm{rel}})$, where $\text{span}(\cdot)$ denotes the embedding space spanned by all linear combinations of the respective column embeddings. 
Thus, any gradient-based optimization applied to $\mathbf{c}_i$ is strictly confined to $\mathrm{span}(\mathbf{V}_{\mathrm{null}})$. 
We thereby reduce the optimization dimensionality from $d$ to $d-r$ and prevent updates from entering the leading score-contributing subspace. Although the residual subspace can still contribute to recommendation scores when its singular values are nonzero,   Theorem 1 in Appendix D shows that the induced perturbation is controlled by its spectral energy.

\subsection{Joint Defense}
Existing multi-attribute unlearning methods rely on iterative unlearning, resulting in poor scalability and prohibitive computational costs.
To enhance scalability, we integrate the collective inferability of multiple attributes into a single, unified metric. 
By minimizing this metric, \method{} enables multi-attribute unlearning in a single optimization step, effectively addressing \textbf{CH2}.

Specifically, leveraging the inherent capability of HSIC to quantify statistical dependence between arbitrary distributions, we extend it into a unified metric tailored for multi-attribute unlearning.

\paragraph{Construction of Distributions.} Under the unbiased HSIC estimator in Appendix B Eq.~\eqref{eq:unbiased_hsic}, we employ a Gaussian kernel for patient embeddings $\mathbf{u}$ and a Kronecker delta kernel for attribute categories $y$:
\begin{equation}
\begin{split}
K_{ij} &= \exp\!\left(-\frac{\|\mathbf{u}_{i} - \mathbf{u}_{j}\|^2}{2\sigma^2}\right), \\
L_{ij} &= \delta\left(y_i,y_j\right)=\begin{cases}1, & \text{if } y_i=y_j \\ 0, & \text{if } y_i\neq y_j\end{cases}.
\end{split}
\label{eq:construction of distribution}
\end{equation}
The estimator in Eq.~\eqref{eq:unbiased_hsic} then uses the diagonal-removed matrices $\widetilde{\mathbf{K}}_{ij}=(1-\delta_{ij})K_{ij}$ and $\widetilde{\mathbf{L}}_{ij}=(1-\delta_{ij})L_{ij}$.
The Kronecker delta kernel induces a block-diagonal structure in $\mathbf{L}$, enabling the minimization of HSIC to effectively neutralize attribute-specific information by decorrelating representations of the same category. Moreover, the bandwidth parameter $\sigma$ in the Gaussian kernel provides additional flexibility, allowing us to further optimize the HSIC estimator in subsequent steps.

\paragraph{Multi-attribute Fusion.} Given a set of target attributes $\mathcal{A} = \{A_1, \ldots, A_k\}$, we construct a composite kernel matrix $\mathbf{L}_{\text{total}}$ through either a 
linear combination or element-wise product fusion:
\begin{equation}
\mathbf{L}_{\text{total}} = \sum_{i=1}^k w_i\mathbf{L}_{A_i} \quad \text{or} \quad \mathbf{L}_{\text{total}} = \prod_{i=1}^k \circ \mathbf{L}_{A_i}.
\label{eq:fusion}
\end{equation}
Weighted fusion allows for flexible, attribute-specific privacy levels, while product fusion imposes a strict joint-dependency constraint to eliminate non-linear correlations across multiple attributes.

\paragraph{Bandwidth Selection via Test Power.} To ensure the unlearning process is driven by the most sensitive dependency metric, which is essential for CH2, we optimize the kernel bandwidth $\sigma$ by maximizing the test power. 
Let $\mathcal{H}_0$ be the null hypothesis of independence, the \textbf{test power} is defined as the probability of correctly rejecting $\mathcal{H}_0$ given a significance level $\alpha$. 
Utilizing the asymptotic normality of the unbiased estimator, the test power converges to:
\begin{equation}
\begin{split}
\Pr\!\left(\sqrt{m}\, \widehat{\operatorname{HSIC}} > T_\alpha \mid \mathcal{H}_1\right) 
&\rightarrow \Phi\!\left(\frac{\sqrt{m}\, \operatorname{HSIC}}{v} - \frac{T_\alpha}{\sqrt{m}\, v}\right),
\end{split}
\end{equation}
where $T_\alpha$ is the rejection threshold and $v$ denotes the asymptotic variance. 
As the sample size $m$ increases, the term $T_\alpha / (\sqrt{m} v)$ becomes negligible, and the detection sensitivity is dominated by the ratio $\operatorname{HSIC}/v$. 
To address \textbf{CH2}, we maximize this ratio to ensure the kernel is optimally tuned to the underlying dependencies:
\begin{equation}
\begin{split}
\sigma_{XY}^\ast &= \mathop{\arg\max}_{\sigma_{XY}}\frac{\mathrm{HSIC}({X},{Y};\sigma_{XY})}{\sqrt{v_{XY}+\epsilon}}, \\
\sigma_{XX}^\ast &= \mathop{\arg\max}_{\sigma_{XX}}\frac{\mathrm{HSIC}({X},{X};\sigma_{XX})}{\sqrt{v_{XX}+\epsilon}},
\end{split}
\label{eq:bandwidth}
\end{equation}
where $\epsilon$ is a small constant in case variance is not positive; $X$ and $Y$ denote the patient-embedding and multi-attribute distributions, while $v_{XY}$ and $v_{XX}$ are the corresponding asymptotic variances of their HSIC estimates.

\paragraph{Multi-Attribute Unlearning Objective.} Using the optimized bandwidths, we define the unlearning loss as:
\begin{equation}
\mathcal{L}_{\text{unlearn}} = \mathrm{HSIC}(\mathbf{X}, \mathbf{Y}; \sigma_{XY}^*) + \gamma \cdot \mathrm{HSIC}(\mathbf{X}, \mathbf{X}; \sigma_{XX}^*).
\label{eq:loss}
\end{equation}
The primary term minimizes statistical dependence between representations and sensitive attributes, while $\gamma$ balances unlearning and duration invariance~\cite{jin2026invariant}.

\paragraph{Computational Implementation} 
Crucially, after \textit{Bandwidth Selection}, the primary term $\text{HSIC}(\mathbf{X}, \mathbf{Y}; \sigma_{XY}^*)$ in Eq.~\eqref{eq:loss} serves as our proposed joint metric, which represents the collective inferability of all specified sensitive attributes. 
To achieve the multi-attribute unlearning objective, we employ the $\widehat{\operatorname{HSIC}}$ estimator as formulated in Eq.~\eqref{eq:unbiased_hsic}. 
Following the distribution construction in Eq.~\eqref{eq:construction of distribution}, the optimization is driven solely by the patient embeddings $\mathbf{u}_i$, while the attribute-based kernel $\mathbf{L}_{\text{total}}$ remains static throughout the unlearning process.
For the Gaussian kernel, the specific gradient of the unlearning loss with respect to the $i$-th patient embedding is formulated as:
\begin{equation}
\nabla_{\hat{\mathbf{u}}^{(i)}} \mathcal{L}_{\text{unlearn}} = \sum_{j=1}^n \left(\hat{\mathbf{u}}^{(i)} - \hat{\mathbf{u}}^{(j)}\right) \left( \frac{\omega_{ij}}{(\sigma_{XY}^{*})^{2}} + \gamma \frac{\omega'_{ij}}{(\sigma_{XX}^{*})^{2}} \right),
\label{eq:gradient}
\end{equation}
where $n$ is the number of patients, and $\omega_{ij}$ and $\omega'_{ij}$ represent the influence weights derived from the interaction between the patient kernel $\mathbf{K}$ and the attribute kernel $\mathbf{L}_{\text{total}}$. 
In each iteration, the embeddings are updated as:
\begin{equation}
\hat{\mathbf{u}}^{(i)(t+1)} = \hat{\mathbf{u}}^{(i)(t)} - \eta \nabla_{\hat{\mathbf{u}}^{(i)}} \mathcal{L}_{\text{unlearn}},
\label{eq:gradient to u}
\end{equation}
where $\eta$ denotes the learning rate. 
Upon convergence, we obtain the optimized embeddings $\mathbf{u}^{*}_{i}$, which satisfy the independence constraints through the optimization of the unlearning.

\subsection{Putting Together}
We summarize the complete procedure of \method{} in Appendix E (Algorithm 1).
By leveraging the decomposition-based re-parameterization from Stage~I (Eq.~\eqref{eq:update u}) and integrating it with the multi-attribute unlearning metric from Stage~II (Eq.~\eqref{eq:loss}), we apply the chain rule~\cite{petersen2008matrix,magnus2019matrix} to the gradient formulated in Eq.~\eqref{eq:gradient}. 
Finally, the resulting update rule for the $i$-th patient's coefficient is derived as:
\begin{equation}
\mathbf{c}_i^{(t+1)} = \mathbf{c}_i^{(t)} - \eta \mathbf{V}_{\mathrm{null}}^\top \nabla_{\hat{\mathbf{u}}^{(i)}} \mathcal{L}_{\text{unlearn}},
\end{equation}
where multiplying by $\mathbf{V}_{\mathrm{null}}^\top$ strictly isolates the performance-relevant components from the unlearning modifications. 
Let $\mathbf{C} \in \mathbb{R}^{n \times (d-r)}$ be the coefficient matrix for all patients. 
Combining the unlearning gradient $\nabla_{\mathbf{U}} \mathcal{L}_{\text{unlearn}} \in \mathbb{R}^{n \times d}$ with the re-parameterization from Stage~I, the global update rule is formulated in matrix form as:
\begin{equation}
\mathbf{C}^{(t+1)} = \mathbf{C}^{(t)} - \eta \left( \nabla_{\mathbf{U}} \mathcal{L}_{\text{unlearn}} \right) \mathbf{V}_{\mathrm{null}}.
\label{eq:dL_dC}
\end{equation}
Upon convergence, the optimized residual component is recombined with the frozen, score-contributing component $\mathbf{U}_{\mathrm{rel}}$. 
This yields the final reconstructed embeddings $\mathbf{U}^{*}$, which effectively achieves multi-attribute unlearning for safe and scalable drug recommendation.

\section{Experiments}\label{sec:exp}
In this section, we provide a comprehensive evaluation of our proposed \method{}, conducting experiments on two
real-world EHR datasets for attribute unlearning in drug recommendation. 
Specifically, we investigate six research questions: \textbf{RQ1}, recommendation performance preservation; \textbf{RQ2}, multi-attribute unlearning effectiveness; \textbf{RQ3}, the trade-off between performance preservation and unlearning; \textbf{RQ4}, the contributions of Stages~I and II; \textbf{RQ5}, hyperparameter sensitivity; and \textbf{RQ6}, computational overhead.

\subsection{Experimental Settings}
\paragraph{Datasets and Evaluation Protocols}
We use two real-world EHR datasets, i.e., MIMIC-III\footnote{\url{https://physionet.org/content/mimiciii/1.4/}}~\cite{johnson2018mimic} and MIMIC-IV\footnote{\url{https://physionet.org/content/mimiciv/3.1/}}~\cite{kan2015multi}, to verify the effectiveness of our proposed methods.
Following ~\cite{yang2023molerec,zhao2024enhancing_depot}, we chose patients who made at least two visits for both datasets and ATC third-level code as target label. For evaluation metrics, we use Jaccard Similarity Score (Jaccard), Average F1 Score (F1), Precision Recall AUC (PR-AUC), and DDI to indicate how well the model aligns with real-world prescribing patterns. We split train:validation:test sets by 4:1:1 for the drug recommendation task~\cite{yang2023molerec,zhao2024enhancing_depot,shang2019gamenet}.

\paragraph{Backbone Models} We evaluate 11 representative drug recommendation models spanning three categories: instance-based, longitudinal, and modality-aware models, including LEAP, GAMENet, and MoleRec. Detailed descriptions are provided in the Appendix C.1.

\paragraph{Scoring Adapter Validation}
With fixed backbone encoders, swapping each native readout for the shared dot-product adapter shifts median absolute relative scores by at most 6.1\% on Jaccard, F1, PR-AUC, and DDI for most backbone--dataset pairs (Appendix C.2, Table~\ref{tab:adapter_effect}).
All subsequent comparisons among unlearning methods adopt this same adapter protocol under matched scoring conditions.

\paragraph{Unlearning Methods}
We compare our proposed \method{} with the original model and two representative attribute unlearning methods as baselines.
\begin{itemize}[leftmargin=*]
\item {\textbf{Original}}: This is the original model without attribute unlearning.
\item {\textbf{D2D}}~\cite{chen2024posttraining}: This method represents the classical and SOTA single-attribute unlearning method, which is achieved through distribution alignment. 
To extend this method to multi-attribute unlearning, we adopt a one-by-one iterative unlearning approach.
\item {\textbf{LEGO}}~\cite{yu2025lego}: This is the only post-training multi-attribute unlearning method, supported by flexibly combining multiple single-attribute unlearning procedures.
\end{itemize}

\begin{table*}[t]
\centering
\scriptsize
\setlength{\tabcolsep}{6pt}
\begin{tabular}{@{}c c c c |
S[table-format=1.4] S[table-format=1.4] S[table-format=1.4]
S[table-format=1.4] S[table-format=1.4] S[table-format=1.4]}
\toprule
Dataset & Model Type & Model & Method
& {Jaccard$\uparrow$} & {F1$\uparrow$} & {PR-AUC$\uparrow$} & {DDI$\downarrow$}
& {Gender$\downarrow$} & {Ethnicity$\downarrow$} \\
\midrule
\multirow{12}{*}{MIMIC-III}
& \multirow{4}{*}{\shortstack{Instance-based \\ model}}
 & \multirow{4}{*}{LEAP} & Original & {0.4963±0.0043} & {0.6543±0.0038} & {0.7580±0.0042} & {0.0782±0.0006} & {0.6510±0.0042} & {0.6061±0.0240} \\
& &  & D2D & {0.4853±0.0040} & \underline{0.6532±0.0036} & {0.7447±0.0041} & \underline{0.0792±0.0006} & {\bfseries {0.4529±0.0059}} & \underline{0.5011±0.0300} \\
& &  & LEGO & \underline{0.4906±0.0042} & {0.6287±0.0037} & \underline{0.7553±0.0042} & {0.0812±0.0006} & \underline{0.5226±0.0049} & {0.5026±0.0243} \\
& &  & \method{} & {\bfseries {0.4963±0.0042}} & {\bfseries {0.6542±0.0038}} & {\bfseries {0.7576±0.0042}} & {\bfseries {0.0781±0.0007}} & {0.5407±0.0044} & {\bfseries {0.4265±0.0255}} \\
\cmidrule{2-10}
& \multirow{4}{*}{\shortstack{Longitudinal \\ model}}
 & \multirow{4}{*}{GAMENet} & Original & {0.4974±0.0031} & {0.6565±0.0029} & {0.7432±0.0032} & {0.0890±0.0005} & {0.7133±0.0054} & {0.6049±0.0410} \\
& &  & D2D & {0.4765±0.0030} & {0.5556±0.0028} & \underline{0.7425±0.0032} & {0.0932±0.0004} & \underline{0.5465±0.0060} & {0.5546±0.0413} \\
& &  & LEGO & \underline{0.4972±0.0031} & \underline{0.6263±0.0029} & {0.7392±0.0032} & {\bfseries {0.0886±0.0005}} & {0.5798±0.0054} & \underline{0.4979±0.0422} \\
& &  & \method{} & {\bfseries {0.4975±0.0031}} & {\bfseries {0.6565±0.0029}} & {\bfseries {0.7431±0.0033}} & \underline{0.0889±0.0005} & {\bfseries {0.5039±0.0027}} & {\bfseries {0.4728±0.0401}} \\
\cmidrule{2-10}
& \multirow{4}{*}{\shortstack{Modality-aware \\ model}}
 & \multirow{4}{*}{MoleRec} & Original & {0.4961±0.0029} & {0.6557±0.0026} & {0.7384±0.0047} & {0.0764±0.0003} & {0.7517±0.0030} & {0.6030±0.0477} \\
& &  & D2D & {0.4948±0.0033} & {0.6341±0.0030} & \underline{0.7138±0.0046} & \underline{0.0779±0.0003} & \underline{0.5168±0.0047} & {0.5365±0.0472} \\
& &  & LEGO & \underline{0.4961±0.0029} & \underline{0.6456±0.0027} & {0.6985±0.0047} & {0.0784±0.0003} & {0.5657±0.0027} & \underline{0.5314±0.0463} \\
& &  & \method{} & {\bfseries {0.4967±0.0028}} & {\bfseries {0.6561±0.0026}} & {\bfseries {0.7281±0.0046}} & {\bfseries {0.0757±0.0003}} & {\bfseries {0.4974±0.0032}} & {\bfseries {0.4447±0.0463}} \\
\midrule
\multirow{12}{*}{MIMIC-IV}
& \multirow{4}{*}{\shortstack{Instance-based \\ model}}
 & \multirow{4}{*}{LEAP} & Original & {0.4343±0.0013} & {0.5880±0.0013} & {0.6954±0.0012} & {0.0851±0.0005} & {0.8470±0.0008} & {0.5833±0.0140} \\
& &  & D2D & {0.4163±0.0011} & {0.5699±0.0011} & {0.5849±0.0010} & \underline{0.0890±0.0006} & {0.6088±0.0009} & {0.5489±0.0157} \\
& &  & LEGO & {\bfseries {0.4344±0.0013}} & \underline{0.5868±0.0013} & \underline{0.6917±0.0012} & {0.0906±0.0005} & \underline{0.5931±0.0009} & \underline{0.5402±0.0131} \\
& &  & \method{} & \underline{0.4332±0.0012} & {\bfseries {0.5880±0.0012}} & {\bfseries {0.6953±0.0012}} & {\bfseries {0.0844±0.0005}} & {\bfseries {0.5055±0.0006}} & {\bfseries {0.4478±0.0104}} \\
\cmidrule{2-10}
& \multirow{4}{*}{\shortstack{Longitudinal \\ model}}
 & \multirow{4}{*}{GAMENet} & Original & {0.4455±0.0015} & {0.6038±0.0015} & {0.6752±0.0017} & {0.0974±0.0004} & {0.8210±0.0007} & {0.6603±0.0172} \\
& &  & D2D & \underline{0.4061±0.0015} & {\bfseries {0.6044±0.0015}} & \underline{0.6746±0.0017} & \underline{0.0977±0.0005} & {0.6787±0.0012} & {0.5514±0.0164} \\
& &  & LEGO & {0.3755±0.0015} & {0.5993±0.0015} & {0.6652±0.0017} & {0.0994±0.0004} & \underline{0.6710±0.0011} & \underline{0.5496±0.0167} \\
& &  & \method{} & {\bfseries {0.4457±0.0015}} & \underline{0.6040±0.0015} & {\bfseries {0.6752±0.0017}} & {\bfseries {0.0976±0.0004}} & {\bfseries {0.5101±0.0012}} & {\bfseries {0.4689±0.0147}} \\
\cmidrule{2-10}
& \multirow{4}{*}{\shortstack{Modality-aware \\ model}}
 & \multirow{4}{*}{MoleRec} & Original & {0.4406±0.0011} & {0.5983±0.0011} & {0.6756±0.0014} & {0.0749±0.0004} & {0.8131±0.0010} & {0.6391±0.0105} \\
& &  & D2D & {0.4405±0.0013} & {0.5982±0.0012} & \underline{0.6744±0.0014} & \underline{0.0798±0.0003} & \underline{0.5948±0.0011} & {0.5241±0.0112} \\
& &  & LEGO & \underline{0.4406±0.0011} & \underline{0.5983±0.0011} & {0.6705±0.0014} & {0.0812±0.0004} & {0.6647±0.0008} & \underline{0.5174±0.0116} \\
& &  & \method{} & {\bfseries {0.4408±0.0011}} & {\bfseries {0.5985±0.0011}} & {\bfseries {0.6752±0.0014}} & {\bfseries {0.0749±0.0004}} & {\bfseries {0.5434±0.0008}} & {\bfseries {0.4719±0.0115}} \\
\bottomrule
\end{tabular}
\caption{Recommendation performance (Jaccard, F1-score, PR-AUC, DDI) and unlearning performance (Attack AUC) of LEAP, GAMENet, and MoleRec on MIMIC-III and MIMIC-IV. Each experiment was repeated 10 times; results are reported as mean $\pm$ standard deviation. Except original, best results are in \textbf{bold} and second-best results are in \underline{underline}. Full results for the remaining backbones are reported in Appendix~\ref{sec:remaining_results} Table~\ref{tab:rest}.}
\label{tab:main_exp}
\end{table*}

\subsection{Results and Discussions}

\paragraph{Drug Recommendation Performance (RQ1)}
To ensure the practical utility of unlearned drug recommendation models, it is imperative to minimize the impact on recommendation performance after unlearning.
As shown in Table~\ref{tab:main_exp} for LEAP, GAMENet, and MoleRec (Appendix~\ref{sec:remaining_results} Table~\ref{tab:rest} for remaining results), different unlearning methods affect recommendation performance to varying degrees.
Specifically, D2D, LEGO, and \method{} exhibit average changes of recommendation performance (PR-AUC $\uparrow$) by -4.18\%, -2.07\%, and -0.06\%, respectively, indicating that \method{} effectively preserves recommendation quality.
Regarding the safety metric (DDI $\downarrow$), these methods show average changes of +5.56\%, +4.12\%, and -0.05\%. This metric is of paramount importance as it directly relates to the safety of recommended drugs, highlighting \method{}'s ability to maintain safety standards.
These results demonstrate that the strategy of decomposing recommendation-relevant components and subsequently freezing them for protection allows \method{} to effectively mitigate performance degradation during the unlearning process.

\paragraph{Attribute Unlearning Performance (RQ2)}
We evaluate unlearning by attribute inference attack success.
Following prior work~\cite{chen2024posttraining, yu2025lego}, we compare Multi-Layer Perceptron (MLP) and XGBoost attackers. Appendix C.2 shows that MLP is the stronger attacker, so the main results use MLP attack AUC (lower is better).
Relative to Original, as shown in Table~\ref{tab:main_exp} and Appendix~\ref{sec:remaining_results} Table~\ref{tab:rest}, D2D, LEGO, and \method{} reduce gender attack AUC by 25.54\%, 22.36\%, and 32.40\% on average, and ethnicity attack AUC by 14.16\%, 15.06\%, and 26.95\%.
\method{} attains the largest drops for both the \textit{binary-class} gender and \textit{multi-class} ethnicity attributes in a single joint step, whereas the baselines require multi-step procedures.
Additional attack metrics are in Appendix C.2.

\begin{figure}[t]
    \centering    \includegraphics[width=\columnwidth]{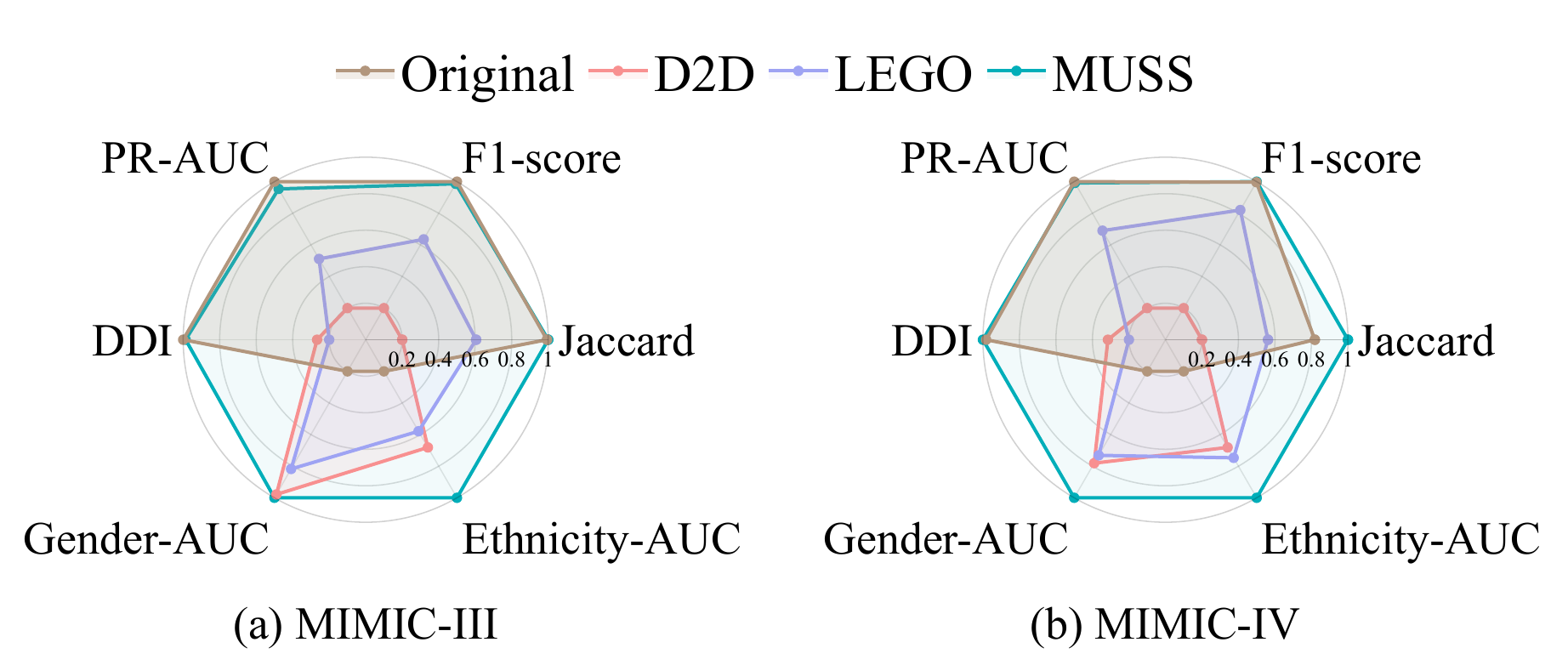}
    \caption{Overall performance of different methods.}
    \label{fig:trade-off}
\end{figure}

\paragraph{Overall Performance (RQ3)}
To evaluate the trade-off between recommendation preservation and unlearning effectiveness, we calculated the average performance across 11 distinct models.
For a fair comparison, all metrics are normalized to a uniform scale, with ``lower-is-better'' $\downarrow$ metrics (DDI, Gender, and Ethnicity AUC) inverted before min-max scaling.
As shown in Figure~\ref{fig:trade-off}, \method{} achieves an optimal balance between recommendation and unlearning among the compared baselines.
Specifically, it maintains recommendation performance at a level nearly comparable to Original while significantly outperforming all baselines in multi-attribute unlearning tasks.

\paragraph{Ablation Study (RQ4)}
We ablate Stage~I (Representation Decomposition) and Stage~II (Joint Defense) on LEAP, GAMENet, and MoleRec as instance-based, longitudinal, and modality-aware representatives on MIMIC-III.
Table~\ref{tab:ablation} compares four settings: (i)~Original pretrained models; (ii)~Decomp.\ only, which freezes the score-relevant subspace but does not apply the HSIC joint objective; (iii)~HSIC+$\gamma$, which optimizes Eq.~\eqref{eq:loss} on the full patient embedding without Stage~I freezing; and (iv)~full \method{}.
All variants report Jaccard, F1, PR-AUC, DDI, and gender/ethnicity attack AUCs under the shared scoring-adapter protocol.
As shown, removing Stage~I could hurt recommendation metrics relative to full \method{}, while removing the HSIC joint objective could higher attack AUCs.
Full \method{} is designed to recover both sides of the trade-off, supporting the necessity of coupling the two stages.

\begin{table}[t]
\centering

\scriptsize
\resizebox{\columnwidth}{!}{%
\setlength{\tabcolsep}{2.2pt}
\renewcommand{\arraystretch}{0.95}
\begin{tabular}{llcccccc}
\toprule
\multirow{2}{*}{\textbf{Model}} &
\multirow{2}{*}{\textbf{Variant}} &
\multicolumn{4}{c}{\textbf{Recommendation}} &
\multicolumn{2}{c}{\textbf{Attack AUC}} \\
\cmidrule(lr){3-6}\cmidrule(lr){7-8}
& &
Jac.$\uparrow$ & F1$\uparrow$ &
PR-AUC$\uparrow$ & DDI$\downarrow$ &
Gen.$\downarrow$ & Ethn.$\downarrow$ \\
\midrule
\multirow{4}{*}{LEAP}
 & Original & 0.4963 & 0.6543 & 0.7580 & 0.0782 & 0.6510 & 0.6061 \\
 & Decomp.  & 0.4750 & 0.6334  & 0.7264 & \textbf{0.0770}   & 0.6145   & 0.6199   \\
 & HSIC+$\gamma$ & 0.4053 & 0.5709 & 0.6992 & 0.0893 & \textbf{0.3344} & 0.4512 \\
 & \method{} & \textbf{0.4963} & \textbf{0.6542} & \textbf{0.7576} & 0.0781 & 0.5407 & \textbf{0.4265} \\
\midrule
\multirow{4}{*}{GAMENet}
 & Original & 0.4974 & 0.6565 & 0.7432 & 0.0890 & 0.7133 & 0.6049 \\
 & Decomp.  & 0.4913 & 0.6508 & 0.7404 & \textbf{0.0885} & 0.6953 & 0.5789  \\
 & HSIC+$\gamma$ & 0.4351 & 0.5987 & 0.6965 & 0.0974 & \textbf{0.4776} & 0.4899 \\
 & \method{} & \textbf{0.4975} & \textbf{0.6565} & \textbf{0.7431} & 0.0889 & 0.5039 & \textbf{0.4728} \\
\midrule
\multirow{4}{*}{MoleRec}
 & Original & 0.4961 & 0.6557 & 0.7384 & 0.0764 & 0.7517 & 0.6030 \\
 & Decomp.  & 0.4899 & 0.6497 & 0.7239 & 0.0762 & 0.6508 & 0.5800 \\
 & HSIC+$\gamma$ & 0.4402 & 0.6038 & 0.7057 & 0.0899 & \textbf{0.3740} & 0.4522 \\
 & \method{} & \textbf{0.4967} & \textbf{0.6561} & \textbf{0.7281} & \textbf{0.0757} & 0.4974 & \textbf{0.4447} \\
\bottomrule
\end{tabular}%
}
\caption{Ablation on three backbones (MIMIC-III). Decomp.: Stage~I only. HSIC+$\gamma$: Eq.~\eqref{eq:loss} without Stage~I. Original/\method{} from Table~\ref{tab:main_exp}.}
\label{tab:ablation}
\end{table}

\begin{figure}[t]
    \centering

    \includegraphics[width=\columnwidth]{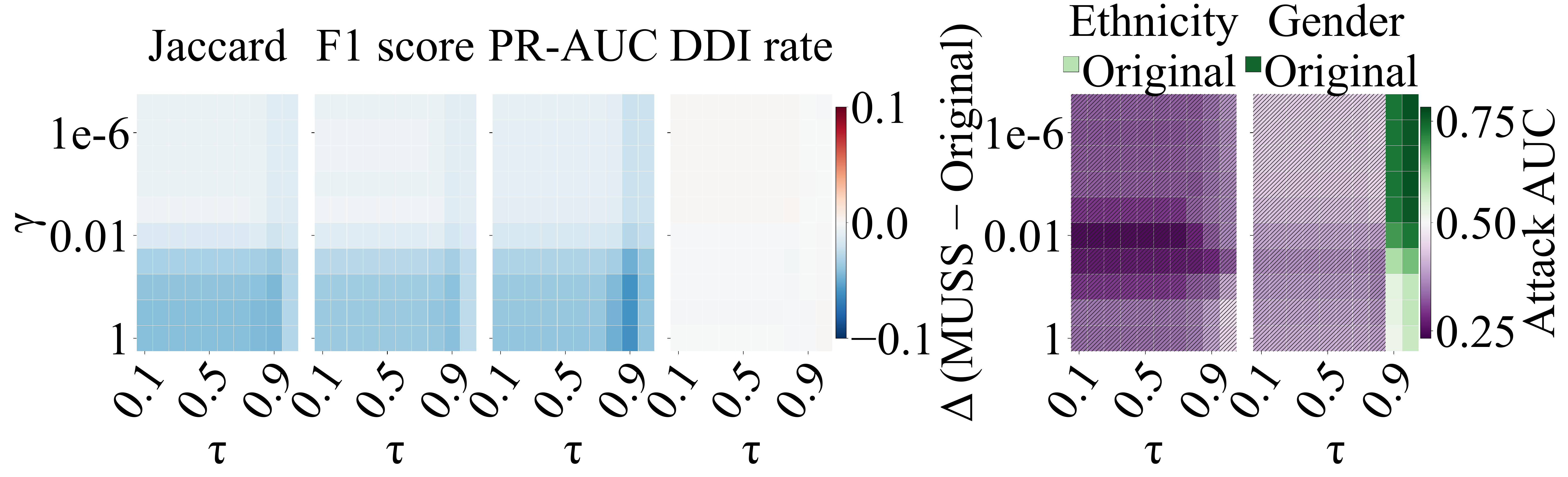}\\
    (a) LEAP\par\vspace{4pt}

    \includegraphics[width=\columnwidth]{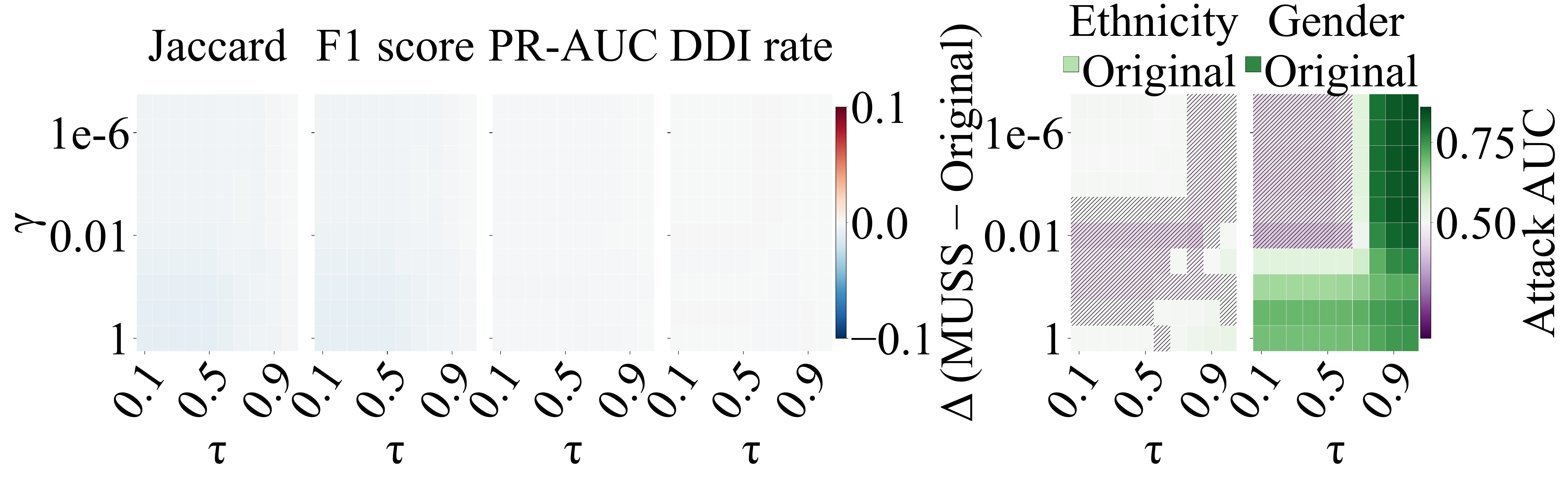}\\
    (b) GAMENet\par\vspace{4pt}

    \includegraphics[width=\columnwidth]{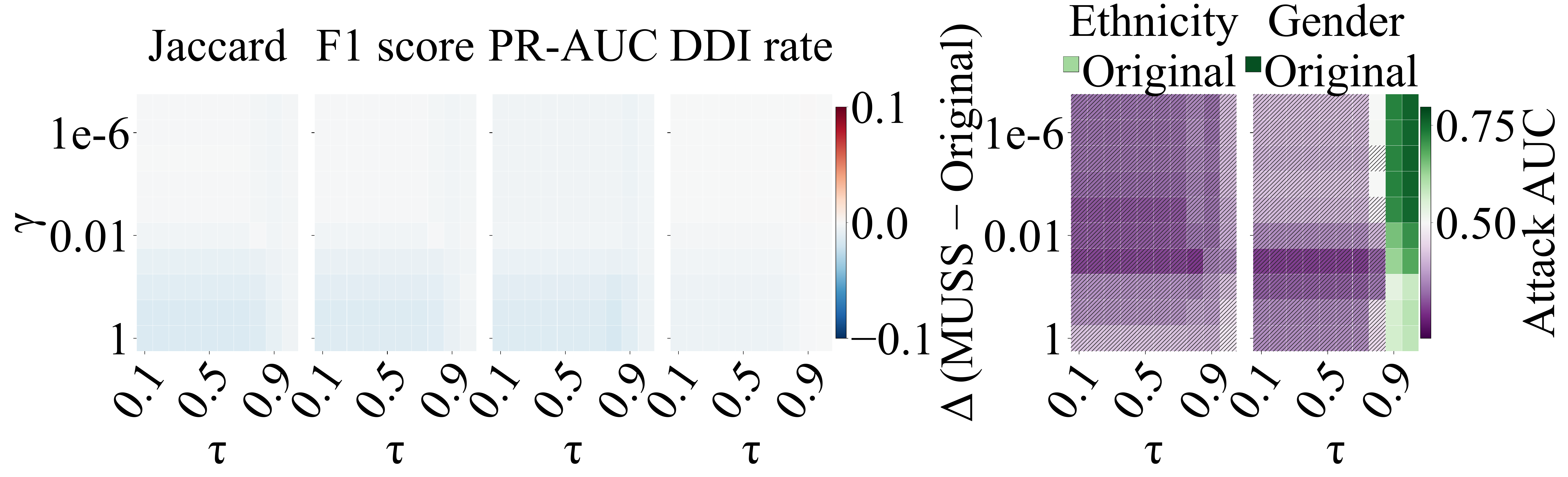}\\
    (c) MoleRec

    \caption{Hyperparameter sensitivity of \method{} on three representative backbones. Columns 1--4: recommendation-metric change vs.\ Original (near zero is better; negative DDI is safer). Columns 5--6: attack AUC (lower is better; Original as reference). Hatched cells: $\mathrm{AUC}<0.5$.}
    \label{fig:sensitivity}
\end{figure}

\paragraph{Hyperparameter Analysis (RQ5)} 
We examine the sensitivity of \method{} to the energy threshold $\tau$ in Eq.\eqref{eq:energy_ratio} and the structure-preservation weight $\gamma$ in Eq.\eqref{eq:loss}. 
Figure~\ref{fig:sensitivity} presents results for LEAP, GAMENet, and MoleRec on MIMIC-III, while Figure 6 in Appendix C.2 reports results for all 11 backbones. 
Across most backbones, recommendation performance remains close to Original over a broad range of $(\tau,\gamma)$ values. 
Specially, The near-white DDI heatmaps indicate negligible changes from Original across settings, confirming stable drug safety.
As $\tau$ increases, the retained rank is non-decreasing, whereas the residual dimension and its spectral energy decrease, tightening the perturbation bound and further protecting recommendation utility. 
As the sensitivity of \method{} varies across backbones, In Appendix C.2 we further analyzes the Stage~I subspace dimensions, revealing how backbone-specific decompositions contribute to the observed performance differences. 
Under most hyperparameter settings, the attack AUCs for both gender and ethnicity also fall below $0.5$. %
Together, these results demonstrate that \method{} is robust to its hyperparameters. 
We therefore adopt the shared setting $\tau=0.6$ and $\gamma=10^{-4}$ for all backbones without per-model retuning.

\paragraph{Efficiency Analysis (RQ6)}
We evaluate the efficiency of unlearning by execution runtime.
To ensure an equitable comparison, the time required for bandwidth selection in \method{} is included.
As shown in Table~\ref{tab:running_time}, \method{} demonstrates superior efficiency in handling multi-attribute unlearning tasks.
Specifically, on MIMIC-III, \method{} achieves runtime reductions of 44.13\% and 50.43\% compared to D2D and LEGO, respectively, while on MIMIC-IV, the improvements reach 31.28\% and 60.92\%.
Unlike D2D and LEGO, whose runtimes escalate while facing multiple attributes unlearning tasks, \method{} utilizes a unified metric to capture the joint inferability of multiple attributes.
This allows for multi-attribute unlearning to be executed in a single step with consistent efficiency.

\begin{table}[t]
\centering

\footnotesize
\begin{tabular}{lccc}
\toprule
Dataset & D2D & LEGO & \method{} \\
\midrule
MIMIC-III & 82.82$\pm$16.13 & 93.36$\pm$12.43 & \textbf{46.27$\pm$10.54} \\
MIMIC-IV  & 252.82$\pm$68.62 & 444.55$\pm$44.26 & \textbf{173.73$\pm$42.67} \\
\bottomrule
\end{tabular}
\caption{Average running time of different methods on two datasets (in seconds).}
\label{tab:running_time}
\end{table}

\section{Conclusion}\label{sec:conclusion}

In this paper, driven by the rigorous precision demands of drug recommendation, we investigate the critical problem of preserving recommendation performance during attribute unlearning, alongside achieving scalable multi-attribute unlearning. 
To the best of our knowledge, we are the first to address the performance preservation problem in attribute unlearning.
Specifically, we identify two key challenges in existing attribute unlearning methods in the context of drug recommendation: %
\textbf{CH1} the inevitable degradation of recommendation performance during unlearning, and %
\textbf{CH2} the significant escalation in computational costs as the number of unlearned attributes increases. 
To address these challenges, we propose \method{}, which fundamentally tackles the performance maintenance problem from a representation decomposition perspective and makes performance preservation controllable while unlearning. 
We further propose a Joint Defense stage with an HSIC-based objective that unlearns multiple attributes in a single step.
Extensive experiments demonstrate that \method{} effectively resolves the performance degradation issue and achieves efficiency in multi-attribute unlearning. 
Although \method{} works only in the dot-product setting, this work demonstrates that our decomposition-based paradigm opens new research directions for the problem of performance preservation in unlearning, extending beyond the domain of drug recommendation.

\section*{Acknowledgments}
This work was supported by the National Natural Science Foundation of China (No.~62402148).
\bibliography{reference}
\clearpage
\appendix
\section{Related Work}\label{sec:related}

\subsection{Drug Recommendation}
Existing drug recommendation models are generally categorized into instance-based and longitudinal modeling approaches~\cite{ali2023deep,shang2019gamenet,yang2023molerec, cvpr/gait3d_v1}. 
Instance-based models generate recommendations solely from a patient's current admission record. 
For instance, Logistic Regression (LR) treats drug recommendation as a multi-label classification task ~\cite{cheng2009combining_LR}. 
To capture label interdependencies, Ensembles of Classifier Chains (ECC) utilizes a chain-structured classification framework ~\cite{read2011classifier_ecc}. 
Furthermore, Lead-Estimate-and-Predict (LEAP) employs a recurrent neural network to formulate the recommendation as a sequential decision-making process ~\cite{zhang2017leap}. 
However, these methods often yield suboptimal performance due to their neglect of a patient's historical medical context.

To address this limitation, longitudinal modeling approaches exploit the comprehensive medical history available in EHRs~\cite{wu2022conditional_cognet,zhao2024enhancing_depot}. 
Representative works include REverse Time Attention (RETAIN), which uses a dual-attention mechanism to weight critical historical events~\cite{choi2016retain}.
Graph Augmented Memory Networks (GAMENet) integrates longitudinal records with external Drug-Drug Interaction (DDI) knowledge graphs ~\cite{shang2019gamenet}. 
Additionally, SafeDrug incorporates molecular topological structures via dual graph encoders to enhance prescription safety ~\cite{yang2021safedrug}. 
Despite these advances, EHRs inherently contain sensitive patient information. Existing models remain vulnerable to AIA, highlighting the urgent need for effective attribute unlearning mechanisms~\cite{zhang2021graph,10184063,zhao2021feasibility}.

\subsection{Recommendation Attribute Unlearning}
Research on attribute unlearning in recommendation systems can be categorized in-training and post-training unlearning~\cite{li2025survey_unlearning,feng2025plug,escobedo2024simultaneous}.

In-training attribute unlearning focuses on integrating privacy constraints during the model training process. 
Ganhör~et~al.~\cite{ganhör2022unlearning} pioneered this domain by incorporating adversarial training into a VAE-based architecture.
Escobed~et~al.~\cite{escobedo2024simultaneous} further extended it to the multi-attribute variant. 
However, in-training methods interfere with the model learning process. The prohibitive computational overhead of retaining makes it infeasible for drug recommendation, where real-time updates are required~\cite{feng2025raid,escobedo2024simultaneous}.

In response, post-training attribute unlearning has emerged as a pluggable alternative, enabling the erasure of attribute information without disrupting the original model learning process~\cite{chen2024posttraining,feng2025plug}. 
%
Li et al.~\cite{li2023making} introduced a distribution alignment approach that maps sensitive embeddings to a privacy-neutral space. Building on this, Chen et al.~\cite{chen2024posttraining} expanded the alignment to handle multi-class attributes. 
Yu et al.~\cite{yu2025lego} proposed the LEGO framework, which utilizes a modular design to decouple and erase attribute information.
Nevertheless, these existing methods still encounter a critical bottleneck: the significant degradation of recommendation performance during unlearning~\cite{yu2025lego,escobedo2024simultaneous}. 
In high-stakes medical informatics, such performance loss is fatal, as any decline in recommendation accuracy can directly lead to medical hazards. This necessitates a new framework that achieves a rigorous balance between privacy protection and recommendation preservation.

\section{Preliminaries}\label{sec:preliminaries}

\subsection{General Drug Recommendation Model}
A typical drug recommendation system consists of two main components: a patient representation module and a drug representation module~\cite{yang2021safedrug,ali2023deep}. Besides, a recommendation interaction module then generates suitable prescriptions. 

\paragraph{Patient Representation}
This module encodes a patient’s longitudinal EHRs into a $d$-dimensional latent embedding~\cite{shang2019gamenet,lv2025medalign}. 
Let $\mathcal{P}$ denote a patient with a sequence of $T$ clinical visits $\mathcal{V} = \{v_1, v_2, \dots, v_T\}$, where each visit $v_t$ is characterized by a set of diagnosis codes $d_t \subseteq \mathcal{D}$ and procedure codes $p_t \subseteq \mathcal{F}$. Most models employ a temporal encoder $f_{\text{temp}}$ (e.g., RNN, GRU, or Transformer) to aggregate visit history into a patient embedding:
\begin{equation}
\mathbf{h}_p^{(t)} = f_{\text{temp}}(v_1, v_2, \dots, v_t).
\end{equation}
\paragraph{Drug Representation}
This module maps the discrete drug set $\mathcal{M} = \{m_1, m_2, \dots, m_{|\mathcal{M}|}\}$ into a continuous embedding space~\cite{cheng2009combining_LR,zhang2017leap}. A drug encoder $f_{\text{drug}}$ takes raw drug features $\mathbf{X}_m$ as input and produces the drug embedding matrix:
\begin{equation}
\mathbf{E}_m = f_{\text{drug}}(\mathbf{X}_m).
\end{equation}
\paragraph{Recommendation Interaction}
The recommendation module takes the patient state $\mathbf{h}_p^{(t)}$ and drug embeddings $\mathbf{E}_m$ as input to predict the optimal drug combination $\hat{Y}_t \subseteq \mathcal{M}$. A common formulation is multi-label classification:
\begin{equation}
\hat{\mathbf{y}}_t = \sigma(\phi(\mathbf{h}_p^{(t)}, \mathbf{E}_m)),
\end{equation}
where $\phi$ is an interaction function (e.g., dot product) and $\sigma$ is the sigmoid activation.
\paragraph{Scoring-adapter protocol.}
Unless otherwise stated, we write the post-encoder patient embedding as $\mathbf{u}\equiv\mathbf{h}_p^{(t)}$ and the drug embedding matrix as $\mathbf{M}\equiv\mathbf{E}_m$.
Post-unlearning recommendation scores are computed by a lightweight \textit{dot-product scoring adapter}
$\hat{\mathbf{y}}=\sigma(\mathbf{u}\mathbf{M}^{\top})$
that unifies the prediction interface across backbone models.
For matrix analyses we also write the corresponding score matrix (pre-sigmoid logits) as $\mathbf{P}=\mathbf{U}\mathbf{M}^{\top}$, where each row of $\mathbf{U}$ is a patient embedding $\mathbf{u}$.
Backbone encoders may remain nonlinear; Stage~I decomposition and the utility bound in Appendix Theorem~\ref{thm:score_bound} act on the adapter logits $\mathbf{P}$; evaluation uses $\hat{\mathbf{y}}=\sigma(\mathbf{P})$ row-wise, not an arbitrary native interaction module $\phi$.
To minimize adverse drug events, a DDI-aware safety loss is typically integrated into the training objective:
\begin{equation}
\mathcal{L}_{\text{total}} = \mathcal{L}_{\text{rec}} + \lambda \cdot \mathcal{L}_{ddi}.
\end{equation}

\subsection{Attack Setting}
Following the settings in the previous research~\cite{li2023making, chen2024posttraining, wu2020joint, zhang2021graph}, the attack process of attribute unlearning is divided into three main phases: exposure, training, and attack.
We adopt a gray-box attack setting during the exposure phase, meaning that not all model parameters are exposed to the attacker; only the embeddings of patients and some of their associated attribute information are revealed.
In the training phase, the attacker trains the attack model on the shadow dataset~\cite{salem2018ml}.
In multiple attribute unlearning, we assume that the attacker trains a separate attack model for each sensitive attribute.
The attack process is framed as a classification task, where the attack model takes patients' embedding as input and the attributes as labels.
In the inference phase, the attacker utilizes their attack model to make predictions.

\subsection{Hilbert–Schmidt Independence Criterion}

The HSIC is a statistical metric for measuring the dependence between two random variables. 

\paragraph{Definition.} Formally, given separable reproducing kernel Hilbert spaces $\mathcal{F}$ and $\mathcal{G}$ with corresponding feature spaces $\mathcal{X}$ and $\mathcal{Y}$, HSIC measures the dependence between two random variables $X \in \mathcal{X}$ and $Y \in \mathcal{Y}$~\cite{gretton2005measuring} by computing the norm of the cross-covariance operator between features transformed by nonlinear kernel mappings $\varphi: \mathcal{X} \rightarrow \mathcal{F}$ and $\psi: \mathcal{Y} \rightarrow \mathcal{G}$:
\begin{equation}
    \begin{split}
    \operatorname{HSIC}(X,Y) ={} & \left\| \mathbb{E}_{XY}[\varphi(X)\psi(Y)^\top] \right. \\
    & \left. - \mathbb{E}_X[\varphi(X)]\mathbb{E}_Y[\psi(Y)]^\top \right\|_{\mathrm{HS}}^2,
    \end{split}
    \end{equation}
where $\|\cdot\|_{\mathrm{HS}}^2$ corresponds to the squared Frobenius norm in the finite-dimensional case. (The kernel feature map $\varphi$ below is distinct from the recommendation interaction $\phi$ above.) 

\paragraph{Unbiased Estimator.} 
Given a sample size $m$, in this paper, we follow Song et al. \cite{song2012feature} and estimate the $\widehat{\operatorname{HSIC}}$ with a set of finite data samples in an unbiased way:
\begin{equation}
\begin{aligned}
\widehat{\operatorname{HSIC}}
= \frac{1}{m(m-3)}\Bigg[
&\operatorname{tr}(\widetilde{\mathbf{K}}\widetilde{\mathbf{L}})
+ \frac{\mathbf{1}^\top\widetilde{\mathbf{K}}\mathbf{1} \cdot \mathbf{1}^\top\widetilde{\mathbf{L}}\mathbf{1}}{(m-1)(m-2)} \\
&- \frac{2\,\mathbf{1}^\top\widetilde{\mathbf{K}}\widetilde{\mathbf{L}}\mathbf{1}}{m-2}
\Bigg],
\end{aligned}
\label{eq:unbiased_hsic}
\end{equation}
where $\widetilde{\mathbf{K}}_{i,j} = (1-\delta_{i,j})k(\mathbf{z}_i, \mathbf{z}_j)$ and $\widetilde{\mathbf{L}}_{i,j} = (1-\delta_{i,j})l(y_i, y_j)$ are diagonal-removed kernel matrices, and $\mathbf{1} \in \mathbb{R}^{m\times 1}$ is the all-ones vector. 

\paragraph{Asymptotic Variance.} For a sufficiently large sample size $m$, the unbiased estimator follows an asymptotic normal distribution under the alternative hypothesis of dependence~\cite{serfling2009approximation}:
\begin{equation}
\sqrt{m}\left(\widehat{\operatorname{HSIC}} - \operatorname{HSIC}\right) \xrightarrow{d} \mathcal{N}(0, v^2),
\end{equation}
where $v^2$ is the asymptotic variance. According to  Song et al.~\cite{song2012feature}, the unbiased estimate of $v^2$ can be formulated as:
\begin{equation}
v^2 = \frac{16}{m}\left(R - \widehat{\operatorname{HSIC}}^2\right), \quad R = (4m)^{-1}(m-1)_3^{-2} \mathbf{g}^\top\mathbf{g},
\end{equation}
where $(m-1)_3$ is the Pochhammer symbol, and the vector $\mathbf{g} \in \mathbb{R}^m$ is defined as:
\begin{equation}
\begin{split}
\mathbf{g} ={} & (m-2)^2(\widetilde{\mathbf{K}} \circ \widetilde{\mathbf{L}})\mathbf{1} - m\,(\widetilde{\mathbf{K}}\mathbf{1}) \circ (\widetilde{\mathbf{L}}\mathbf{1}) \\
& + (\mathbf{1}^\top\widetilde{\mathbf{L}}\mathbf{1})\widetilde{\mathbf{K}}\mathbf{1} + (\mathbf{1}^\top\widetilde{\mathbf{K}}\mathbf{1})\widetilde{\mathbf{L}}\mathbf{1} - (\mathbf{1}^\top\widetilde{\mathbf{K}}\widetilde{\mathbf{L}}\mathbf{1})\mathbf{1} \\
& + (m-2)\left(\operatorname{tr}(\widetilde{\mathbf{K}}\widetilde{\mathbf{L}})\mathbf{1} - \widetilde{\mathbf{K}}\widetilde{\mathbf{L}}\mathbf{1} - \widetilde{\mathbf{L}}\widetilde{\mathbf{K}}\mathbf{1}\right),
\end{split}
\end{equation}
where $\circ$ denotes the element-wise multiplication, and we write $\mathbf{g}$ (rather than $\mathbf{h}$) to avoid conflict with the patient state $\mathbf{h}_p^{(t)}$.

\section{Experimental Details}
\subsection{Experiment Settings}
\label{implement_exprimental_settings}
\subsubsection{Drug Recommendation Model}
\label{backbone_models}
To comprehensively evaluate \method{}, we adopt 11 representative drug recommendation methods as backbones, organized into three categories:

\paragraph{(1) Instance-based methods:}
\begin{itemize}[leftmargin=*]
    \item \textbf{LR}~\cite{cheng2009combining_LR} is a traditional recommendation method that incorporates L1 regularization. We train a separate binary classifier for each label in multi-label classification.
    \item \textbf{ECC}~\cite{read2011classifier_ecc} applies boosting-based ensemble learning for multi-label classification.
    \item \textbf{LEAP}~\cite{zhang2017leap} formulates multi-label ranking to sequential decision-making, with a recurrent decoder to model label dependencies and content-based attention for label instance mapping.
\end{itemize}

\paragraph{(2) Longitudinal methods:}
\begin{itemize}[leftmargin=*]
    \item \textbf{RETAIN}~\cite{choi2016retain} predicts a patient's future drug combinations based on their historical visit records, utilizing RNN and reverse time attention mechanism.
    \item \textbf{MICRON}~\cite{yang2021change_micron} utilizes a recurrent residual learning model to capture drug and disease changes between consecutive visits, enabling incremental learning of new patient characteristics.
    \item \textbf{GAMENet}~\cite{shang2019gamenet} leverages memory neural networks and DDI conflict relations to capture historical medication data for improving drug recommendations.
    \item \textbf{COGNet}~\cite{wu2022conditional_cognet} retrieves patients' historical diagnoses/drugs and mines their relationship with the current diagnosis, which is embedded in the Transformer as a plug-in.
    \item \textbf{LAMRec}~\cite{tang2024lamrec} is a label-aware multi-view drug recommendation model that integrates cross-attention and contrastive learning to enhance patient representation and label utilization.
\end{itemize}

\paragraph{(3) Modality-aware methods:}
\begin{itemize}[leftmargin=*]
    \item \textbf{SafeDrug}~\cite{yang2021safedrug} encodes the molecular structure information of medications for enhancing the accuracy and safety of drug recommendations.
    \item \textbf{MoleRec}~\cite{yang2023molerec} improves drug recommendation by leveraging molecular substructure interactions and patient-substructure relevance to identify efficacy-driving substructures.
    \item \textbf{DEPOT}~\cite{zhao2024enhancing_depot} is a State-Of-The-Art (SOTA) drug recommendation framework that decomposes drug molecules into semantic motif trees and models interactions among these motifs.
\end{itemize}

\subsubsection{Data Preprocessing} 
We conducted experiments on the MIMIC-III and MIMIC-IV datasets, retaining only patients with at least two hospital visits that concurrently recorded medications, diagnoses, and procedures. 
Following standard protocols~\cite{yang2021safedrug,shang2019gamenet,yang2023molerec}, drugs were mapped from NDC to RxNorm and subsequently to ATC-4 level (first four characters). 
The drug vocabulary was restricted to the top 300 most frequent medications present in the molecular structure resource. 
Similarly, we filtered for the top 2,000 diagnosis codes and the most frequent procedure codes based on their full ICD-9-CM representations. A DDI adjacency matrix was constructed by projecting compound-level interaction pairs onto ATC-based drug vocabulary, with frequency-based filtering applied to ensure statistical significance. 
The final cohort statistics are summarized in Table~\ref{tab:dataset_stats}.
\begin{table}[t]
\centering

\small
\begin{tabular}{lrr}
\toprule
\textbf{Items} & \textbf{MIMIC-III} & \textbf{MIMIC-IV} \\
\midrule
\# of patients & 6,350 & 50,644 \\
\# of visits & 15,031 & 119,207 \\
\# of diagnoses & 1,903 & 2,000 \\
\# of procedures & 1,409 & 2,419 \\
\# of medications & 131 & 131 \\
\# of DDI pairs & 448 & 448 \\
\midrule
Avg. \# of visits per patient & 2.37 & 2.35 \\
Avg. \# of diagnoses per visit & 13.31 & 11.48 \\
Avg. \# of procedures per visit & 4.52 & 2.71 \\
Avg. \# of drugs per visit & 19.20 & 13.42 \\
\bottomrule
\end{tabular}
\caption{Statistics of MIMIC-III and MIMIC-IV datasets.}
\label{tab:dataset_stats}
\end{table}

\subsubsection{Parameters Setting. }For the backbone models, we adopted the hyperparameters specified in the original paper, including embedding dimensions, the number of hidden layers, and strides. 
Regarding the unlearning configurations, we uniformly set the number of epochs to 500 and the learning rate to 0.005, while the remaining settings were aligned with the D2D and LEGO methods following~\cite{yu2025lego,li2023making}. 
We constructed a two-layer MLP as the attack model, featuring a hidden layer dimension of 100 and a softmax output layer. 
The learning rate for the MLP was set to $1 \times 10^{-4}$, and the training was conducted for 2,000 iterations to ensure convergence.
Specifically, in \method{} we set $\tau$ to 0.6 and $\gamma$ to $10^{-4}$, and construct $\mathbf{L}_{\text{total}}$ via element-wise product fusion ($\texttt{prod}$) in Eq.~\eqref{eq:fusion}.

\subsubsection{Hardware Information}
All models and algorithms are implemented using Python 3.12 and PyTorch 2.8.0. 
The experiments are conducted on a server running Ubuntu 22.04, equipped with an Intel(R) Xeon(R) Platinum 8470Q CPU, 90GB of RAM, and an NVIDIA GeForce RTX 5090 (32GB) GPU.

\subsection{Implement Experiment Results}
\subsubsection{Effect of the Scoring Adapter}
\label{sec:adapter_effect}
As Stage~I analysis and the utility bound are defined on a shared post-encoder readout, we examined whether replacing each backbone's native interaction with the dot-product scoring adapter altered recommendation quality.
For every backbone, we kept the pretrained patient and drug encoders fixed and compared native scores with adapter scores $\hat{\mathbf{y}}=\sigma(\mathbf{u}\mathbf{M}^{\top})$.
We report Jaccard, F1, PR-AUC, and DDI on MIMIC-III and MIMIC-IV.
As shown in Table~\ref{tab:adapter_effect}, replacing the native readout with the dot-product adapter changed recommendation metrics modestly for most backbones.
Across the 11 backbones on MIMIC-III and MIMIC-IV, median absolute relative changes were 2.7\% for PR-AUC, 6.1\% for DDI, 2.7\% for Jaccard, and 2.3\% for F1.
The largest shifts occurred for RETAIN on MIMIC-III (PR-AUC +12.5\%, Jaccard +31.1\%) and MICRON on MIMIC-IV (DDI $-$33.1\% relative); otherwise, PR-AUC and Jaccard remained within 5\% relative change for 14/22 and 17/22 pairs, respectively.
These results indicate that the shared adapter preserves recommendation utility for most backbones and provides a consistent readout for Stage~I decomposition and for all main-text comparisons.
Unless otherwise stated, recommendation metrics in the main experiments therefore follow this scoring-adapter protocol.

\begin{table*}[t]
    \centering
    \scriptsize
    \setlength{\tabcolsep}{4pt}
    \renewcommand{\arraystretch}{0.96}
    \begin{tabular}{llcccccccc}
        \toprule
        \multirow{2}{*}{\textbf{Model}} &
        \multirow{2}{*}{\textbf{Scoring}} &
        \multicolumn{4}{c}{\textbf{MIMIC-III}} &
        \multicolumn{4}{c}{\textbf{MIMIC-IV}} \\
        \cmidrule(lr){3-6}\cmidrule(lr){7-10}
        & &
        \textbf{Jaccard}$\uparrow$ & \textbf{F1}$\uparrow$ &
        \textbf{PR-AUC}$\uparrow$ & \textbf{DDI}$\downarrow$ &
        \textbf{Jaccard}$\uparrow$ & \textbf{F1}$\uparrow$ &
        \textbf{PR-AUC}$\uparrow$ & \textbf{DDI}$\downarrow$ \\
        \midrule
        \multicolumn{10}{@{}l}{\textit{Instance-based models}} \\
        \addlinespace[1pt]
        \multirow{2}{*}{LR}
        & Native  & 0.4979 & 0.6565 & 0.7804 & 0.0855 & 0.4153 & 0.5686 & 0.7358 & 0.0911 \\
        & Adapter & 0.4661 & 0.6271 & 0.7411 & 0.0589 & 0.4123 & 0.5654 & 0.6913 & 0.0615 \\
        \addlinespace[2pt]
        \multirow{2}{*}{ECC}
        & Native  & 0.4940 & 0.6524 & 0.7712 & 0.0831 & 0.4307 & 0.6245 & 0.7392 & 0.0869 \\
        & Adapter & 0.4812 & 0.6408 & 0.7571 & 0.0790 & 0.4227 & 0.5767 & 0.6964 & 0.0756 \\
        \addlinespace[2pt]
        \multirow{2}{*}{LEAP}
        & Native  & 0.4925 & 0.6678 & 0.7597 & 0.0788 & 0.4380 & 0.5118 & 0.6342 & 0.0707 \\
        & Adapter & 0.4963 & 0.6543 & 0.7580 & 0.0782 & 0.4343 & 0.5880 & 0.6954 & 0.0851 \\
        \midrule
        \multicolumn{10}{@{}l}{\textit{Longitudinal models}} \\
        \addlinespace[1pt]
        \multirow{2}{*}{RETAIN}
        & Native  & 0.4238 & 0.5877 & 0.7206 & 0.0825 & 0.5798 & 0.7297 & 0.6724 & 0.0906 \\
        & Adapter & 0.5556 & 0.7070 & 0.8104 & 0.0854 & 0.5769 & 0.7104 & 0.8082 & 0.0928 \\
        \addlinespace[2pt]
        \multirow{2}{*}{MICRON}
        & Native  & 0.464 & 0.6252 & 0.7495 & 0.0893 & 0.4768 & 0.5838 & 0.6981 & 0.0870 \\
        & Adapter & 0.5087 & 0.6661 & 0.7611 & 0.0639 & 0.4518 & 0.6083 & 0.6938 & 0.0582 \\
        \addlinespace[2pt]
        \multirow{2}{*}{GAMENet}
        & Native  & 0.5144 & 0.6706 & 0.7640 & 0.0853 & 0.4585 & 0.6159 & 0.7055 & 0.0930 \\
        & Adapter & 0.4974 & 0.6565 & 0.7432 & 0.0890 & 0.4455 & 0.6038 & 0.6752 & 0.0974 \\
        \addlinespace[2pt]
        \multirow{2}{*}{COGNet}
        & Native  & 0.4556 & 0.6173 & 0.7023 & 0.0770 & 0.4062 & 0.6104 & 0.6005 & 0.0893 \\
        & Adapter & 0.4403 & 0.6038 & 0.7054 & 0.0907 & 0.4131 & 0.5730 & 0.6511 & 0.0971 \\
        \addlinespace[2pt]
        \multirow{2}{*}{LAMRec}
        & Native  & 0.4359 & 0.6218 & 0.7415 & 0.0899 & 0.4584 & 0.5485 & 0.6718 & 0.0962 \\
        & Adapter & 0.4484 & 0.6129 & 0.7315 & 0.0942 & 0.4077 & 0.5659 & 0.6679 & 0.1017 \\
        \midrule
        \multicolumn{10}{@{}l}{\textit{Modality-aware models}} \\
        \addlinespace[1pt]
        \multirow{2}{*}{SafeDrug}
        & Native  & 0.5107 & 0.6682 & 0.7618 & 0.0833 & 0.4875 & 0.5967 & 0.6784 & 0.0768 \\
        & Adapter & 0.5033 & 0.6610 & 0.7580 & 0.0899 & 0.4921 & 0.6448 & 0.7387 & 0.0840 \\
        \addlinespace[2pt]
        \multirow{2}{*}{MoleRec}
        & Native  & 0.5100 & 0.6672 & 0.7613 & 0.0744 & 0.4331 & 0.5846 & 0.6942 & 0.0748 \\
        & Adapter & 0.4961 & 0.6557 & 0.7384 & 0.0764 & 0.4406 & 0.5983 & 0.6756 & 0.0749 \\
        \addlinespace[2pt]
        \multirow{2}{*}{DEPOT}
        & Native  & 0.5064 & 0.6902 & 0.7781 & 0.0714 & 0.4388 & 0.6157 & 0.6696 & 0.0814 \\
        & Adapter & 0.5226 & 0.6787 & 0.7683 & 0.0760 & 0.4500 & 0.6079 & 0.6879 & 0.0815 \\
        \bottomrule
    \end{tabular}
\caption{Recommendation performance using each backbone's native scoring function and the shared dot-product scoring adapter. The pretrained encoders are fixed, and only the post-encoder readout is changed.}
\label{tab:adapter_effect}
\end{table*}

\subsubsection{Results on the Remaining Backbones}
\label{sec:remaining_results}
Table~\ref{tab:rest} reports the backbones omitted from Table~\ref{tab:main_exp}.
The protocol, metrics, and highlighting rules are unchanged.

\begin{table*}[t]
\centering

\resizebox{\linewidth}{!}{
\scriptsize

\begin{tabular}{@{}c c c |
S[table-format=1.4] S[table-format=1.4] S[table-format=1.4] S[table-format=1.4] S[table-format=1.4] S[table-format=1.4] |
S[table-format=1.4] S[table-format=1.4] S[table-format=1.4] S[table-format=1.4] S[table-format=1.4] S[table-format=1.4]}

\toprule

\multirow{2}{*}{Model Type} & \multirow{2}{*}{Model} & \multirow{2}{*}{Method}
& \multicolumn{6}{c|}{MIMIC-III}
& \multicolumn{6}{c}{MIMIC-IV} \\

\cmidrule(lr){4-9} \cmidrule(lr){10-15}

&
&
& {Jaccard$\uparrow$} & {F1$\uparrow$} & {PR-AUC$\uparrow$} & {DDI$\downarrow$}
& {Gender$\downarrow$} & {Ethnicity$\downarrow$}
& {Jaccard$\uparrow$} & {F1$\uparrow$} & {PR-AUC$\uparrow$} & {DDI$\downarrow$}
& {Gender$\downarrow$} & {Ethnicity$\downarrow$} \\

\midrule

\multirow{8}{*}{\shortstack{Instance-based \\ model}} 
& \multirow{4}{*}{LR} & Original & {0.4661±0.0047} & {0.6271±0.0042} & {0.7411±0.0043} & {0.0589±0.0007} & {0.6137±0.0029} & {0.5870±0.0267} & {0.4123±0.0014} & {0.5654±0.0013} & {0.6913±0.0014} & {0.0615±0.0005} & {0.8189±0.0003} & {0.6171±0.0085} \\
& & D2D & {0.4573±0.0037} & \underline{0.6183±0.0036} & {0.7176±0.0042} & {0.0628±0.0007} & \underline{0.4535±0.0086} & {0.5501±0.0291} & {0.3978±0.0014} & {0.5206±0.0014} & {0.6841±0.0014} & \underline{0.0630±0.0005} & {0.5223±0.0009} & {0.5907±0.0096} \\
& & LEGO & \underline{0.4648±0.0047} & {0.6068±0.0042} & \underline{0.7212±0.0043} & {\bfseries {0.0592±0.0007}} & {0.5178±0.0040} & \underline{0.5419±0.0271} & \underline{0.4120±0.0014} & \underline{0.5365±0.0013} & \underline{0.6896±0.0014} & {0.0689±0.0005} & \underline{0.4181±0.0005} & \underline{0.5516±0.0086} \\
& & \method{} & {\bfseries {0.4658±0.0042}} & {\bfseries {0.6267±0.0038}} & {\bfseries {0.7399±0.0045}} & \underline{0.0600±0.0009} & {\bfseries {0.4053±0.0037}} & {\bfseries {0.4860±0.0232}} & {\bfseries {0.4123±0.0014}} & {\bfseries {0.5654±0.0014}} & {\bfseries {0.6913±0.0014}} & {\bfseries {0.0616±0.0006}} & {\bfseries {0.3175±0.0006}} & {\bfseries {0.4808±0.0080}} \\
\cmidrule{2-15}
& \multirow{4}{*}{ECC} & Original & {0.4812±0.0048} & {0.6408±0.0044} & {0.7571±0.0034} & {0.0790±0.0011} & {0.6427±0.0041} & {0.5979±0.0261} & {0.4227±0.0015} & {0.5767±0.0015} & {0.6964±0.0013} & {0.0756±0.0006} & {0.8089±0.0005} & {0.6319±0.0119} \\
& & D2D & \underline{0.4813±0.0047} & \underline{0.6408±0.0044} & {0.7469±0.0034} & {0.0881±0.0011} & {\bfseries {0.4946±0.0064}} & \underline{0.5219±0.0255} & {0.4221±0.0016} & \underline{0.5761±0.0016} & \underline{0.6859±0.0013} & \underline{0.0776±0.0006} & \underline{0.5892±0.0005} & {0.5271±0.0113} \\
& & LEGO & {0.4710±0.0048} & {0.6306±0.0044} & \underline{0.7501±0.0034} & \underline{0.0856±0.0011} & {0.5373±0.0038} & {0.5270±0.0247} & \underline{0.4227±0.0015} & {0.5740±0.0015} & {0.6844±0.0013} & {0.0786±0.0006} & {0.6085±0.0007} & {\bfseries {0.5170±0.0131}} \\
& & \method{} & {\bfseries {0.4827±0.0042}} & {\bfseries {0.6422±0.0040}} & {\bfseries {0.7568±0.0035}} & {\bfseries {0.0789±0.0012}} & \underline{0.5273±0.0039} & {\bfseries {0.4145±0.0193}} & {\bfseries {0.4228±0.0014}} & {\bfseries {0.5768±0.0014}} & {\bfseries {0.6960±0.0012}} & {\bfseries {0.0757±0.0006}} & {\bfseries {0.4845±0.0008}} & \underline{0.5192±0.0118} \\
\midrule
\multirow{16}{*}{\shortstack{Longitudinal \\ model}} 
& \multirow{4}{*}{RETAIN} & Original & {0.5556±0.0033} & {0.7070±0.0027} & {0.8104±0.0029} & {0.0854±0.0013} & {0.5698±0.0033} & {0.5523±0.0323} & {0.5769±0.0014} & {0.7104±0.0012} & {0.8082±0.0011} & {0.0928±0.0008} & {0.7197±0.0012} & {0.6092±0.0112} \\
& & D2D & \underline{0.5076±0.0035} & \underline{0.7045±0.0029} & {\bfseries {0.8105±0.0029}} & \underline{0.0867±0.0012} & \underline{0.4027±0.0043} & {\bfseries {0.4835±0.0296}} & {0.5246±0.0017} & {0.6660±0.0015} & {0.7822±0.0014} & {0.0973±0.0008} & {\bfseries {0.5155±0.0007}} & {0.5789±0.0112} \\
& & LEGO & {0.4553±0.0035} & {0.7032±0.0028} & \underline{0.8104±0.0029} & {0.0894±0.0013} & {0.4466±0.0050} & {0.5187±0.0295} & \underline{0.5769±0.0014} & \underline{0.7004±0.0012} & \underline{0.7912±0.0011} & \underline{0.0948±0.0008} & {0.5203±0.0009} & \underline{0.5221±0.0111} \\
& & \method{} & {\bfseries {0.5556±0.0032}} & {\bfseries {0.7071±0.0025}} & {0.8099±0.0031} & {\bfseries {0.0853±0.0015}} & {\bfseries {0.3765±0.0047}} & \underline{0.4901±0.0277} & {\bfseries {0.5776±0.0013}} & {\bfseries {0.7109±0.0011}} & {\bfseries {0.8085±0.0011}} & {\bfseries {0.0926±0.0008}} & \underline{0.5157±0.0006} & {\bfseries {0.4679±0.0139}} \\
\cmidrule{2-15}
& \multirow{4}{*}{MICRON} & Original & {0.5087±0.0036} & {0.6661±0.0032} & {0.7611±0.0040} & {0.0639±0.0005} & {0.6912±0.0026} & {0.6233±0.0382} & {0.4518±0.0012} & {0.6083±0.0011} & {0.6938±0.0013} & {0.0582±0.0003} & {0.7759±0.0006} & {0.6289±0.0122} \\
& & D2D & {0.4892±0.0038} & {0.5755±0.0034} & \underline{0.7595±0.0042} & \underline{0.0659±0.0005} & {0.5137±0.0024} & \underline{0.5145±0.0385} & {0.4331±0.0013} & {0.5902±0.0013} & {0.6699±0.0012} & {0.0928±0.0002} & \underline{0.5776±0.0007} & \underline{0.5096±0.0073} \\
& & LEGO & {\bfseries {0.5086±0.0034}} & \underline{0.6506±0.0031} & {0.7511±0.0040} & {0.0684±0.0005} & \underline{0.5045±0.0043} & {0.5754±0.0368} & \underline{0.4518±0.0012} & \underline{0.6013±0.0012} & \underline{0.6732±0.0013} & \underline{0.0592±0.0003} & {\bfseries {0.5575±0.0003}} & {0.5174±0.0114} \\
& & \method{} & \underline{0.5085±0.0041} & {\bfseries {0.6662±0.0036}} & {\bfseries {0.7624±0.0040}} & {\bfseries {0.0640±0.0006}} & {\bfseries {0.4652±0.0055}} & {\bfseries {0.4660±0.0358}} & {\bfseries {0.4519±0.0011}} & {\bfseries {0.6084±0.0011}} & {\bfseries {0.6936±0.0013}} & {\bfseries {0.0582±0.0003}} & {0.5795±0.0005} & {\bfseries {0.4514±0.0114}} \\
\cmidrule{2-15}
& \multirow{4}{*}{COGNet} & Original & {0.4403±0.0029} & {0.6038±0.0029} & {0.7054±0.0031} & {0.0907±0.0007} & {0.5994±0.0042} & {0.5700±0.0272} & {0.4131±0.0012} & {0.5730±0.0012} & {0.6511±0.0017} & {0.0971±0.0003} & {0.8111±0.0012} & {0.6226±0.0131} \\
& & D2D & \underline{0.4119±0.0027} & {0.5438±0.0027} & {0.6955±0.0031} & {\bfseries {0.0900±0.0006}} & \underline{0.4851±0.0044} & \underline{0.5212±0.0262} & {0.4027±0.0013} & {0.5426±0.0013} & \underline{0.6405±0.0017} & {\bfseries {0.0965±0.0003}} & \underline{0.5917±0.0017} & {0.5169±0.0118} \\
& & LEGO & {0.4002±0.0028} & \underline{0.5854±0.0028} & \underline{0.7015±0.0031} & {0.0974±0.0007} & {0.4997±0.0055} & {0.5346±0.0290} & \underline{0.4031±0.0012} & \underline{0.5628±0.0012} & {0.6391±0.0017} & {0.0979±0.0003} & {0.6699±0.0010} & \underline{0.5082±0.0137} \\
& & \method{} & {\bfseries {0.4404±0.0029}} & {\bfseries {0.6040±0.0028}} & {\bfseries {0.7053±0.0030}} & \underline{0.0907±0.0007} & {\bfseries {0.4600±0.0017}} & {\bfseries {0.4884±0.0285}} & {\bfseries {0.4130±0.0012}} & {\bfseries {0.5730±0.0012}} & {\bfseries {0.6511±0.0017}} & \underline{0.0970±0.0003} & {\bfseries {0.5713±0.0010}} & {\bfseries {0.4829±0.0133}} \\
\cmidrule{2-15}
& \multirow{4}{*}{LAMRec} & Original & {0.4484±0.0024} & {0.6129±0.0023} & {0.7315±0.0027} & {0.0942±0.0006} & {0.6270±0.0034} & {0.7221±0.0354} & {0.4077±0.0012} & {0.5659±0.0012} & {0.6679±0.0019} & {0.1017±0.0005} & {0.6734±0.0011} & {0.7606±0.0111} \\
& & D2D & {0.3030±0.0021} & {0.4528±0.0024} & {0.4821±0.0032} & \underline{0.0952±0.0006} & \underline{0.4797±0.0039} & {0.6621±0.0277} & {0.3907±0.0014} & {0.4349±0.0015} & {0.5279±0.0018} & {0.1094±0.0004} & \underline{0.5235±0.0013} & \underline{0.6351±0.0084} \\
& & LEGO & \underline{0.4476±0.0024} & \underline{0.6021±0.0023} & \underline{0.6916±0.0028} & {0.0966±0.0007} & {0.5001±0.0041} & \underline{0.6263±0.0308} & \underline{0.4056±0.0012} & \underline{0.5649±0.0012} & \underline{0.6358±0.0019} & \underline{0.1017±0.0005} & {0.5690±0.0011} & {0.6459±0.0123} \\
& & \method{} & {\bfseries {0.4492±0.0024}} & {\bfseries {0.6130±0.0022}} & {\bfseries {0.7312±0.0025}} & {\bfseries {0.0941±0.0008}} & {\bfseries {0.4653±0.0028}} & {\bfseries {0.3826±0.0326}} & {\bfseries {0.4076±0.0013}} & {\bfseries {0.5659±0.0013}} & {\bfseries {0.6676±0.0019}} & {\bfseries {0.1014±0.0005}} & {\bfseries {0.3945±0.0010}} & {\bfseries {0.5204±0.0123}} \\
\midrule
\multirow{8}{*}{\shortstack{Modality-aware \\ model}} 
& \multirow{4}{*}{SafeDrug} & Original & {0.5033±0.0040} & {0.6610±0.0037} & {0.7580±0.0040} & {0.0899±0.0005} & {0.6933±0.0038} & {0.6458±0.0454} & {0.4921±0.0029} & {0.6448±0.0025} & {0.7387±0.0028} & {0.0840±0.0005} & {0.8624±0.0009} & {0.7483±0.0079} \\
& & D2D & {0.4852±0.0042} & \underline{0.6506±0.0039} & \underline{0.7579±0.0042} & {0.0980±0.0005} & {\bfseries {0.4778±0.0046}} & \underline{0.5577±0.0448} & {0.4900±0.0025} & {0.6429±0.0022} & \underline{0.7363±0.0027} & {\bfseries {0.0828±0.0004}} & \underline{0.5701±0.0014} & {0.5641±0.0067} \\
& & LEGO & \underline{0.5033±0.0040} & {0.6123±0.0037} & {0.7482±0.0040} & \underline{0.0942±0.0005} & {0.5073±0.0061} & {0.5618±0.0461} & \underline{0.4921±0.0029} & \underline{0.6448±0.0025} & {0.7278±0.0028} & \underline{0.0840±0.0005} & {0.6500±0.0007} & \underline{0.5306±0.0078} \\
& & \method{} & {\bfseries {0.5035±0.0040}} & {\bfseries {0.6612±0.0037}} & {\bfseries {0.7581±0.0040}} & {\bfseries {0.0898±0.0005}} & \underline{0.4949±0.0064} & {\bfseries {0.4744±0.0436}} & {\bfseries {0.4922±0.0027}} & {\bfseries {0.6449±0.0023}} & {\bfseries {0.7421±0.0027}} & {0.0842±0.0005} & {\bfseries {0.5378±0.0011}} & {\bfseries {0.5117±0.0097}} \\
\cmidrule{2-15}
& \multirow{4}{*}{DEPOT} & Original & {0.5226±0.0034} & {0.6787±0.0032} & {0.7683±0.0041} & {0.0760±0.0005} & {0.6017±0.0040} & {0.6500±0.0386} & {0.4500±0.0016} & {0.6079±0.0015} & {0.6879±0.0015} & {0.0815±0.0005} & {0.7189±0.0009} & {0.7314±0.0140} \\
& & D2D & {0.5126±0.0033} & \underline{0.6604±0.0031} & {\bfseries {0.7687±0.0040}} & \underline{0.0776±0.0005} & \underline{0.5849±0.0035} & \underline{0.5393±0.0441} & {0.4488±0.0016} & {0.6066±0.0015} & \underline{0.6863±0.0015} & {0.0905±0.0005} & {0.6030±0.0008} & {0.5236±0.0128} \\
& & LEGO & \underline{0.5129±0.0034} & {0.6560±0.0032} & {0.7044±0.0041} & {0.0795±0.0005} & {0.5880±0.0038} & {0.5488±0.0376} & \underline{0.4500±0.0016} & {\bfseries {0.6082±0.0015}} & {0.6833±0.0015} & \underline{0.0904±0.0005} & \underline{0.5947±0.0009} & \underline{0.5210±0.0130} \\
& & \method{} & {\bfseries {0.5224±0.0039}} & {\bfseries {0.6685±0.0036}} & \underline{0.7683±0.0043} & {\bfseries {0.0759±0.0005}} & {\bfseries {0.5439±0.0041}} & {\bfseries {0.4067±0.0381}} & {\bfseries {0.5010±0.0016}} & \underline{0.6079±0.0015} & {\bfseries {0.6877±0.0015}} & {\bfseries {0.0815±0.0005}} & {\bfseries {0.4579±0.0011}} & {\bfseries {0.4477±0.0133}} \\

\bottomrule
\end{tabular}
}
\caption{Recommendation and unlearning performance results on MIMIC-III and MIMIC for remaining backbone models. The protocol matches Table~\ref{tab:main_exp}.}
\label{tab:rest}
\end{table*}

\subsubsection{Unlearning Details} 
\label{unlearning_details}
\begin{figure}[t]
    \centering
    \includegraphics[width=0.8\columnwidth]{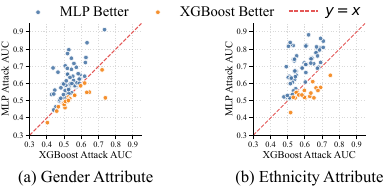}
    \caption{Performance of two representative attack models.}
    \label{fig:attack}
\end{figure}

To choose the attacker used in the main results, we compare a Multi-Layer Perceptron (MLP) with XGBoost under the same attribute-inference setting~\cite{chen2024posttraining, yu2025lego}.
Figure~\ref{fig:attack} shows that MLP attains higher attack AUC and is therefore the stronger attacker. All attack AUC numbers in the main text are measured with this MLP attacker.

To further evaluate unlearning effectiveness against attribute inference attacks, we conducted experiments across three representative backbone models: LEAP, GAMENet, and MoleRec. 
The corresponding auxiliary metrics are reported in Table~\ref{tab:attack_details}.
While the AUC is presented as the primary metric in our main results, these additional metrics provide a more granular view of privacy leakage. 
Specifically, for the binary classification task (Gender), we employ Accuracy (Acc.), Precision (Prec.), and Recall (Rec.) to observe the specific trade-offs in the attacker’s ability to identify sensitive attributes. 
For the multi-class classification task (Ethnicity), we utilize Balanced Accuracy (bAcc) and F1 instead of standard accuracy. 
This choice is motivated by the inherent class imbalance in clinical datasets, where bAcc and F1 offer a more robust assessment of the attack performance across minority groups. 
As demonstrated in Table~\ref{tab:attack_details}, our proposed \method{} consistently achieves the lowest values across all metrics compared to the original and baseline unlearning methods (D2D and LEGO). 
The significant reduction in attack performance indicates that \method{} effectively erases sensitive attribute information from the learned embeddings, thereby providing superior privacy protection across diverse model architectures.
\begin{table}[t]
    \centering

    \scriptsize
    \resizebox{\columnwidth}{!}{%
    \sisetup{
        table-format=1.4,
        table-number-alignment=center,
        detect-weight=true
    }
    \setlength{\tabcolsep}{2.5pt}
    \renewcommand{\arraystretch}{0.8}
    \setlength{\extrarowheight}{0pt}
    \begin{tabular}{ll SSS SS}
    \toprule
    \multirow{2}{*}{\textbf{Model}} & \multirow{2}{*}{\textbf{Method}}
    & \multicolumn{3}{c}{\textbf{Gender}}
    & \multicolumn{2}{c}{\textbf{Ethnicity}} \\
    \cmidrule(lr){3-5} \cmidrule(lr){6-7}
    & & {Acc.$\downarrow$} & {Prec.$\downarrow$} & {Rec.$\downarrow$}
      & {bAcc$\downarrow$} & {F1$\downarrow$} \\
    \midrule

    \multirow{4}{*}{LEAP}
    & Original  & 0.6134 & 0.6161 & 0.6018 & 0.4251 & 0.4325 \\
    & D2D       & 0.5413 & 0.5438 & 0.5569 & 0.3080 & 0.3631 \\
    & LEGO      & 0.5252 & 0.5280 & 0.6010 & 0.3648 & 0.4048 \\
    & \method{} & \bfseries 0.4356 & \bfseries 0.5256 & \bfseries 0.4830 & \bfseries 0.2485 & \bfseries 0.3554 \\
    \midrule

    \multirow{4}{*}{GAMENet}
    & Original  & 0.5080 & 0.5878 & 0.5204 & 0.4434 & 0.5003 \\
    & D2D       & 0.6247 & 0.6211 & 0.6486 & 0.4283 & 0.5063 \\
    & LEGO      & 0.4940 & 0.5129 & 0.5130 & 0.3645 & 0.4165 \\
    & \method{} & \bfseries 0.4522 & \bfseries 0.5051 & \bfseries 0.4266 & \bfseries 0.2694 & \bfseries 0.3574 \\
    \midrule

    \multirow{4}{*}{MoleRec}
    & Original  & 0.5673 & 0.5634 & 0.5460 & 0.3940 & 0.4068 \\
    & D2D       & 0.5320 & 0.5276 & 0.5213 & 0.3218 & 0.3485 \\
    & LEGO      & 0.5643 & 0.5592 & 0.5443 & 0.3485 & 0.3664 \\
    & \method{} & \bfseries 0.5072 & \bfseries 0.4496 & \bfseries 0.4942 & \bfseries 0.3024 & \bfseries 0.3146 \\
    \bottomrule
    \end{tabular}}
\caption{Detailed metrics of unlearning performance.}
\label{tab:attack_details}
\end{table}
\subsubsection{Full Hyperparameter Analysis}
\label{sec:full_sensitivity}
\begin{figure*}[t]
    \centering

    \begin{minipage}{0.49\textwidth}
        \centering
        \includegraphics[width=\linewidth]{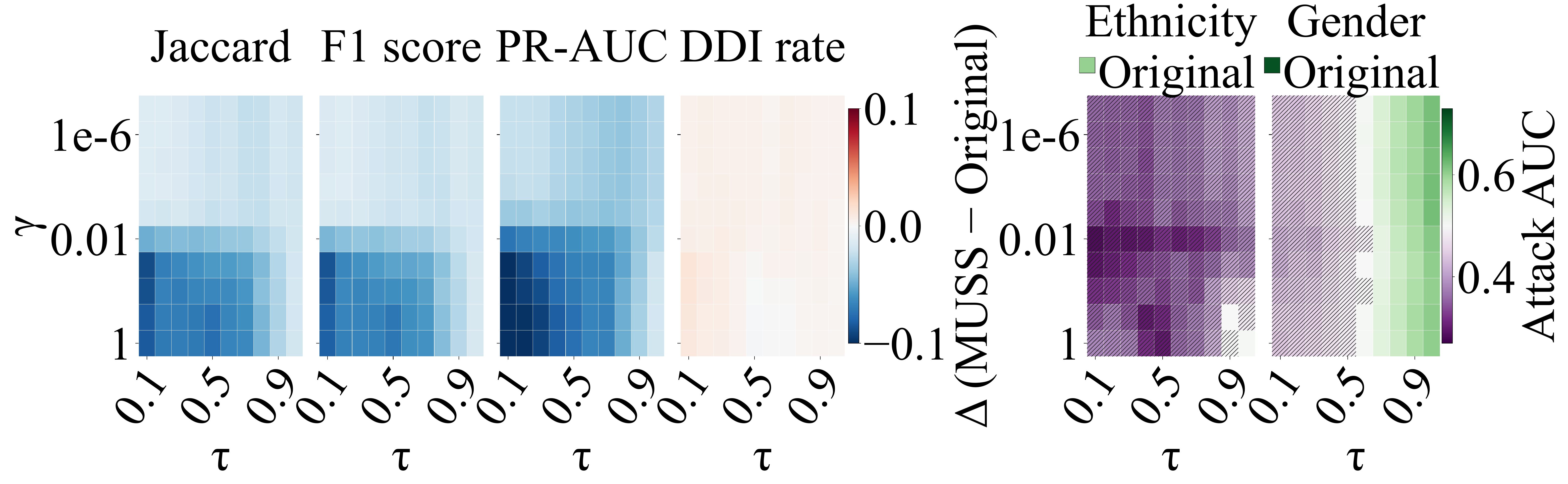}\\
        (a) LR
    \end{minipage}
    \hfill
    \begin{minipage}{0.49\textwidth}
        \centering
        \includegraphics[width=\linewidth]{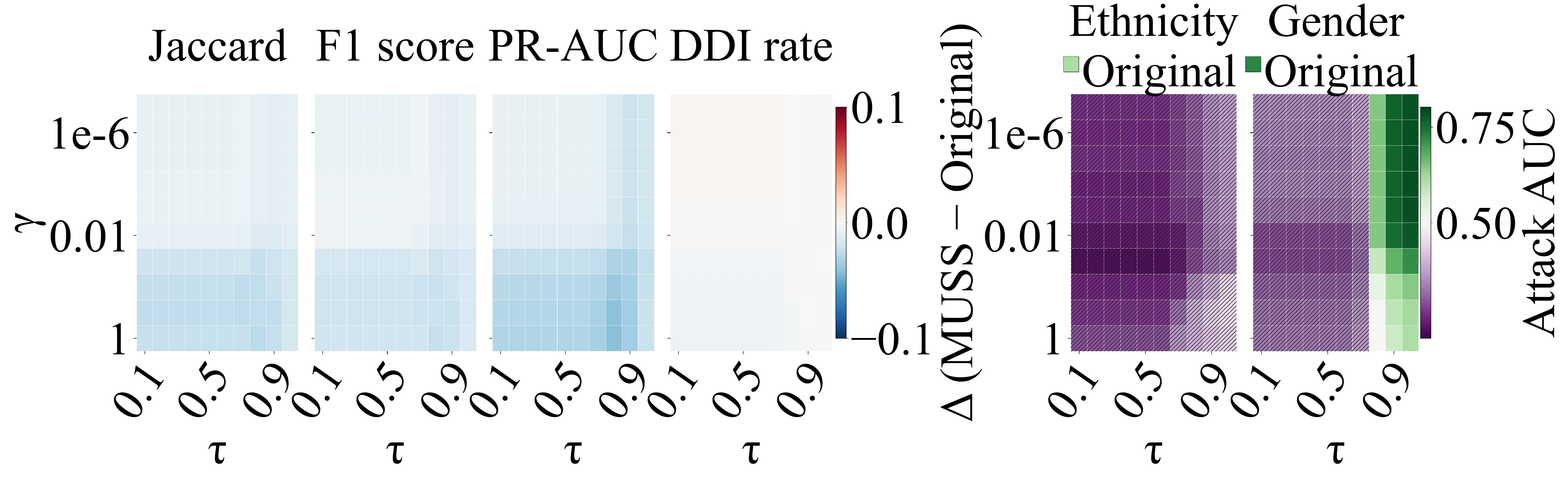}\\
        (b) ECC
    \end{minipage}\\[1pt]

    \begin{minipage}{0.49\textwidth}
        \centering
        \includegraphics[width=\linewidth]{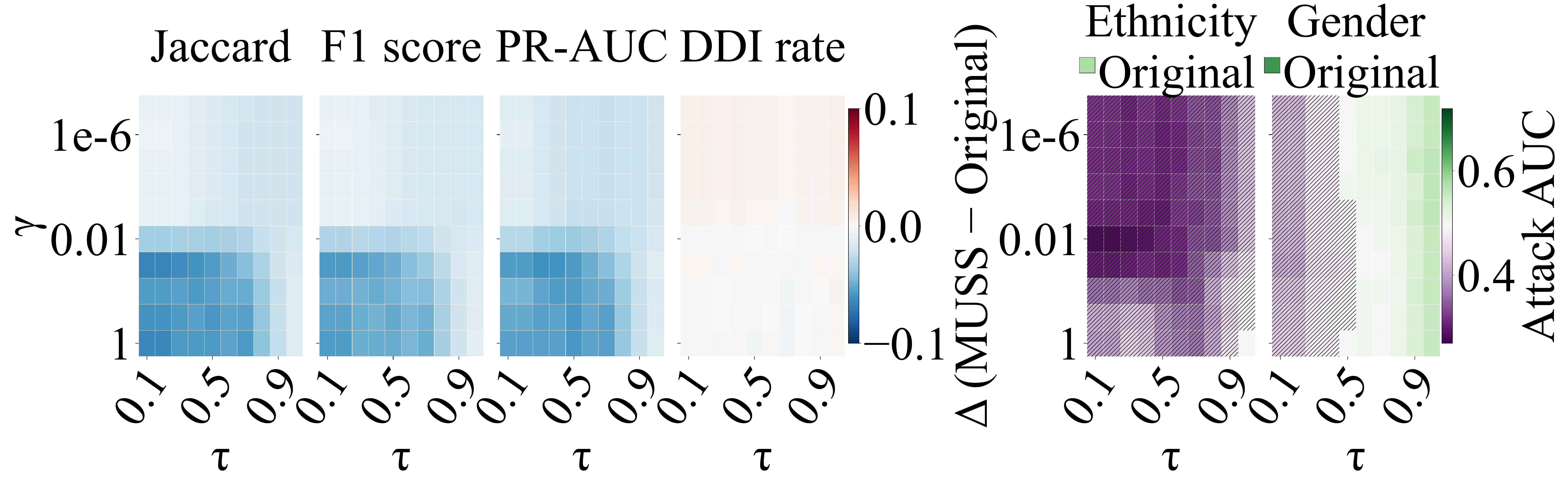}\\
        (c) RETAIN
    \end{minipage}
    \hfill
    \begin{minipage}{0.49\textwidth}
        \centering
        \includegraphics[width=\linewidth]{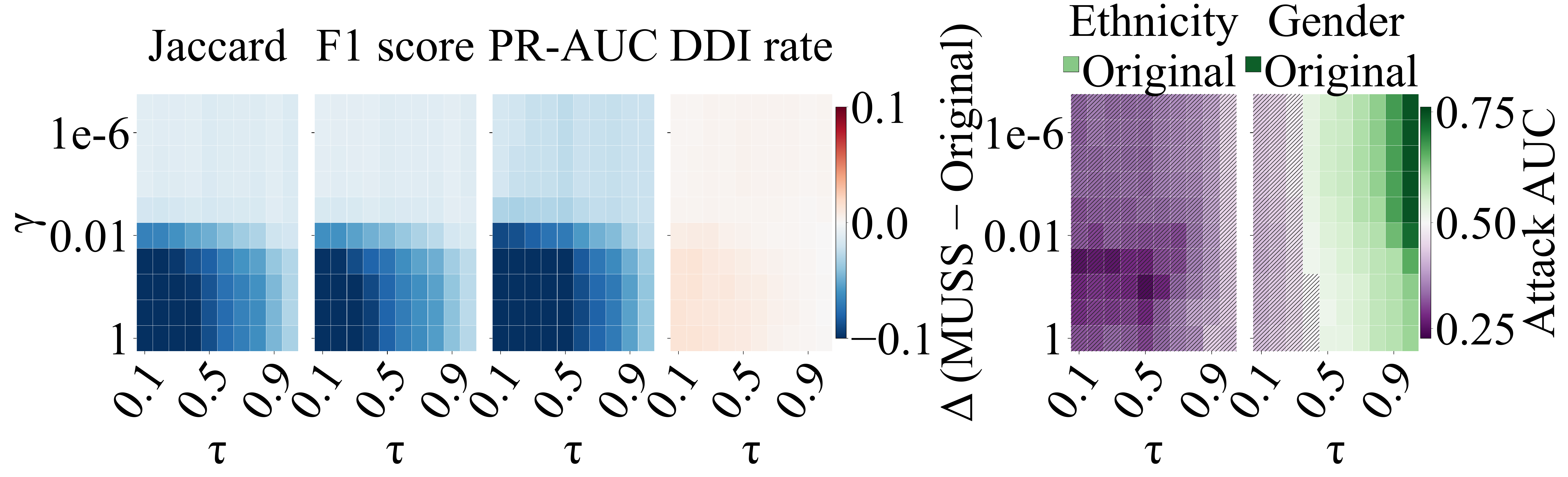}\\
        (d) MICRON
    \end{minipage}\\[1pt]

    \begin{minipage}{0.49\textwidth}
        \centering
        \includegraphics[width=\linewidth]{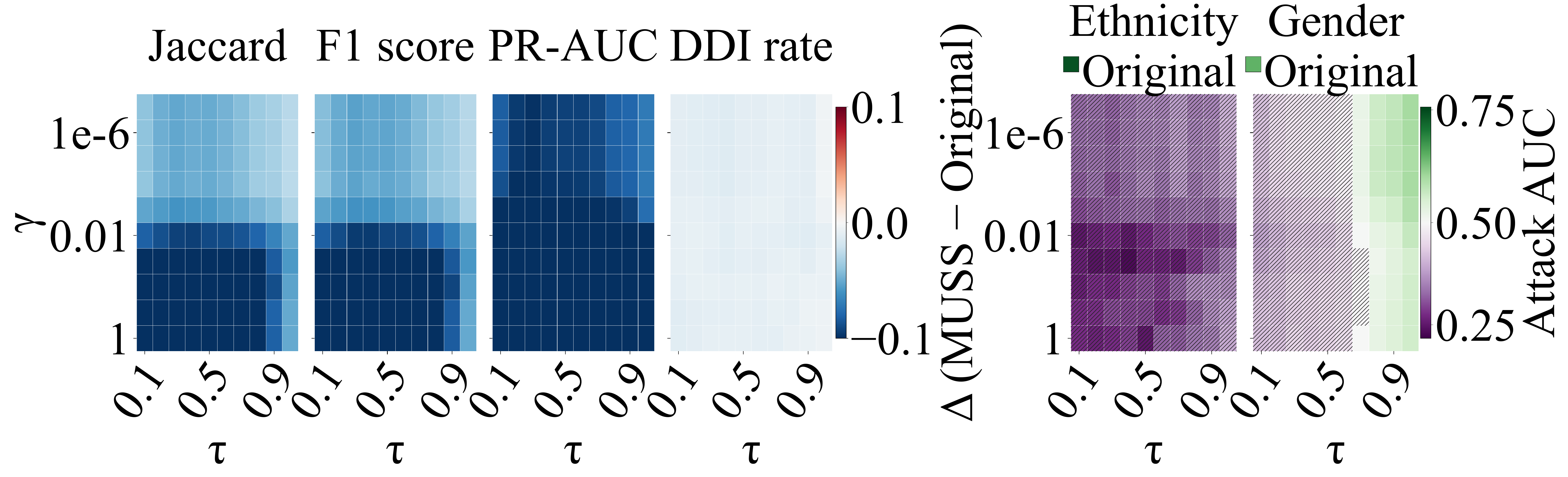}\\
        (e) LAMRec
    \end{minipage}
    \hfill
    \begin{minipage}{0.49\textwidth}
        \centering
        \includegraphics[width=\linewidth]{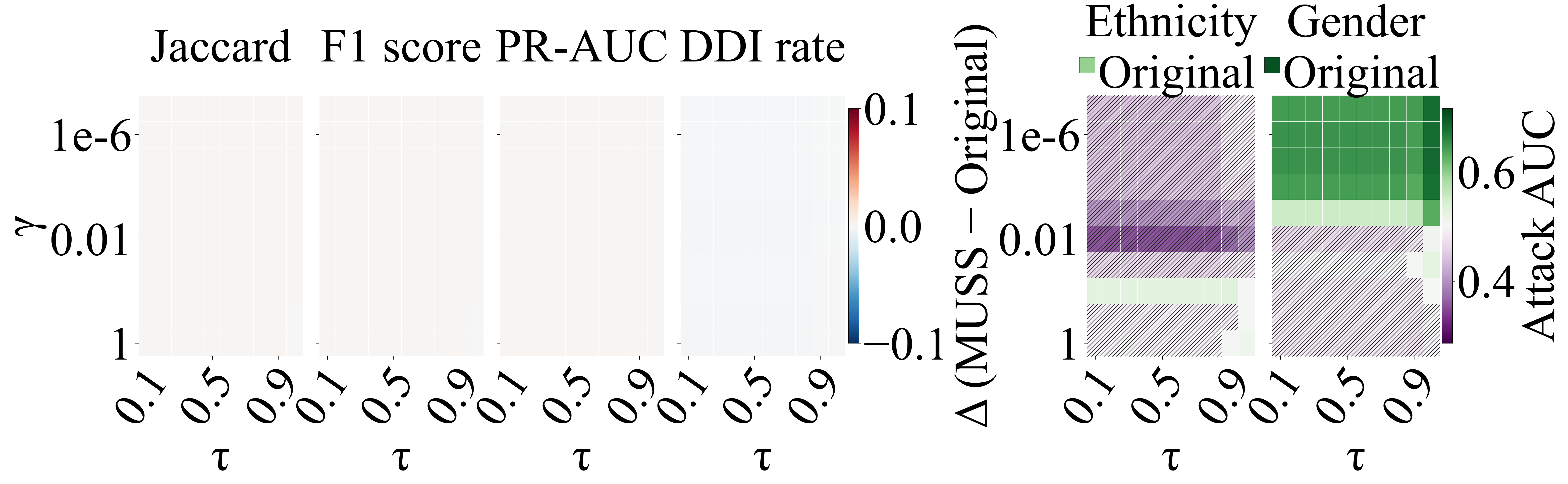}\\
        (f) COGNet
    \end{minipage}\\[1pt]

    \begin{minipage}{0.49\textwidth}
        \centering
        \includegraphics[width=\linewidth]{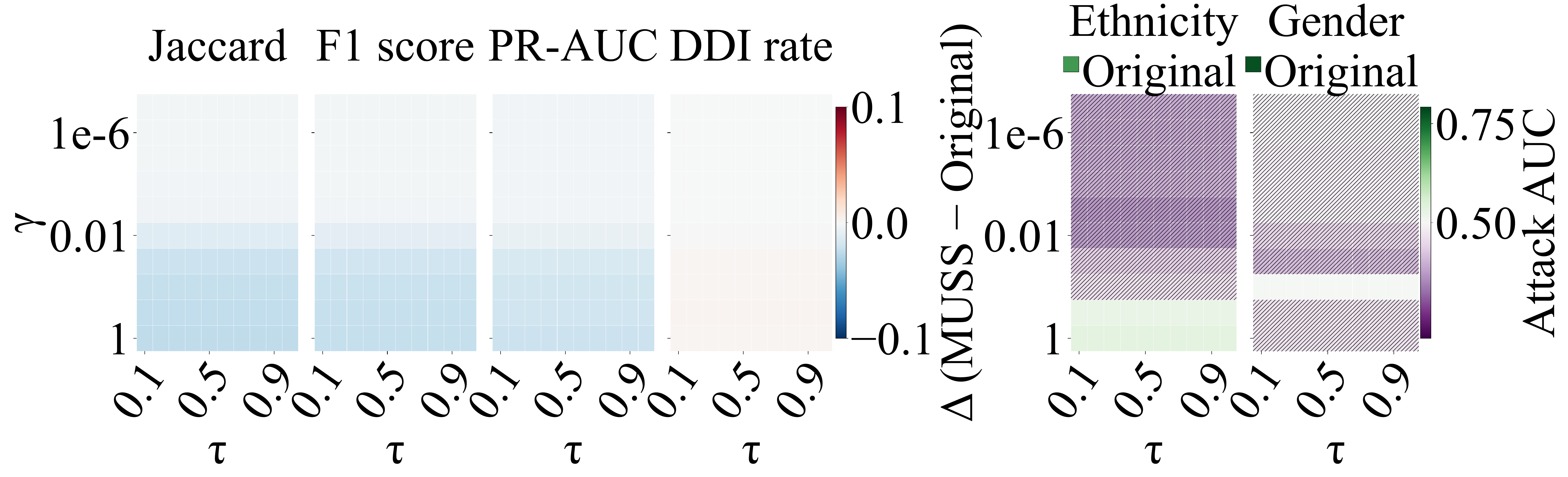}\\
        (g) SafeDrug
    \end{minipage}
    \hfill
    \begin{minipage}{0.49\textwidth}
        \centering
        \includegraphics[width=\linewidth]{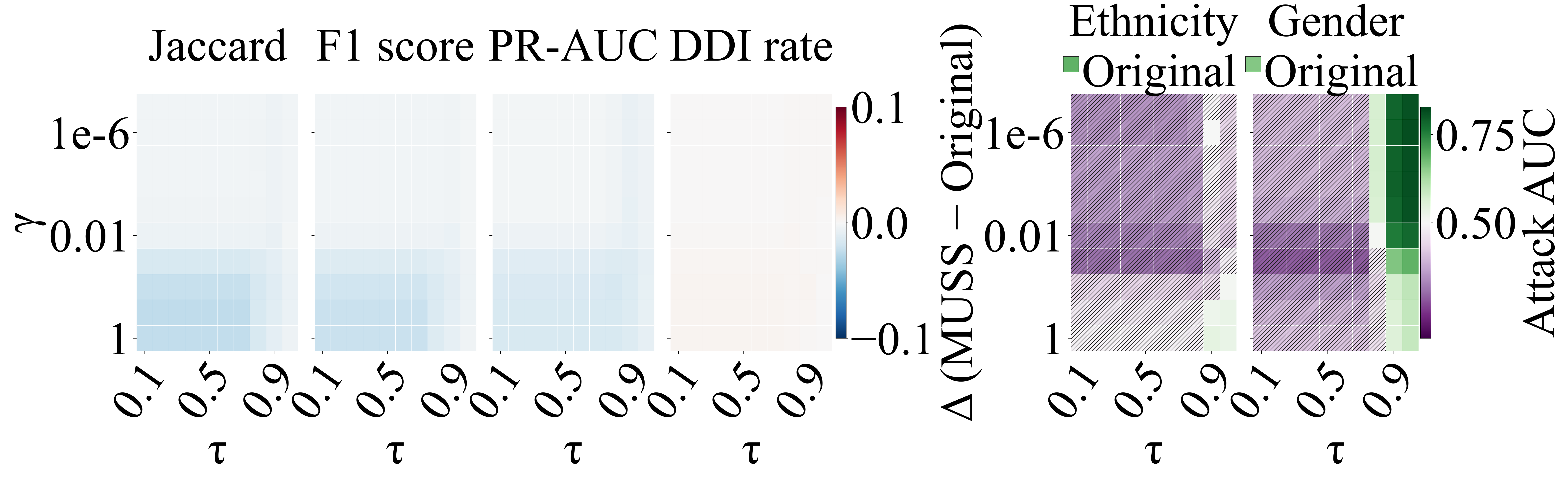}\\
        (h) DEPOT
    \end{minipage}

    \caption{Hyperparameter sensitivity of \method{} on the remaining eight backbone models. The notation follows Figure~\ref{fig:sensitivity}.}
    \label{fig:full_sensitivity}
\end{figure*}

Figure~\ref{fig:full_sensitivity} complements the representative results in Figure~\ref{fig:sensitivity} with the remaining eight backbone models.
Together, the complete 11-model analysis supports the use of the shared setting $\tau=0.6$ and $\gamma=10^{-4}$ across all three backbone categories without model-specific hyperparameter tuning.

\subsubsection{Stage~I Subspace Dimension Analysis}
\label{sec:subspace_dimension_analysis}
To characterize how backbone heterogeneity affects Stage~I decomposition, we apply Eq.~\eqref{eq:energy_ratio} to each pretrained backbone at every evaluated value of $\tau$.
For each setting, we record the effective SVD dimension $q$, the retained rank $r$, and the residual dimension $q-r$ available for Stage~II updates.
Here, $q$ is the number of singular directions represented by the decomposition; $q=64$ for ten backbones, whereas LAMRec uses a compact decomposition with $q=131$ for its 512-dimensional embeddings.
Table~\ref{tab:subspace_dimensions} reports these quantities on MIMIC-III, with each entry shown as $r\,|\,q-r$ (retained $|$ residual).
Because $q$ differs across backbones, the retained proportion $r/q$ provides the appropriate normalized comparison.
At the shared setting $\tau=0.6$, the retained proportion ranges from 1.6\% to 32.8\% across the 11 backbones, while the residual dimension ranges from 43 to 88.
These backbone-dependent decompositions are consistent with the observed variation in recommendation-utility preservation; however, the final perturbation also depends on the residual update magnitude and the tail singular values, as established in Theorem~\ref{thm:score_bound}.

\begin{table*}[t]
    \centering   
    \scriptsize
    \setlength{\tabcolsep}{2.5pt}
    \renewcommand{\arraystretch}{1.12}
    \begin{tabular*}{\textwidth}{@{\extracolsep{\fill}}lc*{10}{c}@{}}
        \toprule
        Model & $q$ & \multicolumn{10}{c}{Energy threshold $\tau$} \\
        \cmidrule(lr){3-12}
        & & 0.10 & 0.20 & 0.30 & 0.40 & 0.50
        & \textbf{0.60} & 0.70 & 0.80 & 0.90 & 0.95 \\
        \midrule
        \multicolumn{12}{@{}l}{\textit{Instance-based models}} \\
        \addlinespace[1pt]
        LR      & 64 & 2|62 & 5|59 & 8|56 & 12|52 & 16|48 & \textbf{21|43} & 26|38 & 33|31 & 43|21 & 51|13 \\
        ECC     & 64 & 1|63 & 1|63 & 1|63 & 1|63 & 1|63 & \textbf{1|63} & 2|62 & 10|54 & 24|40 & 34|30 \\
        LEAP    & 64 & 1|63 & 1|63 & 1|63 & 1|63 & 1|63 & \textbf{1|63} & 1|63 & 2|62 & 13|51 & 22|42 \\
        \addlinespace[3pt]
        \multicolumn{12}{@{}l}{\textit{Longitudinal models}} \\
        \addlinespace[1pt]
        RETAIN  & 64 & 1|63 & 1|63 & 4|60 & 8|56 & 12|52 & \textbf{17|47} & 22|42 & 30|34 & 41|23 & 49|15 \\
        MICRON  & 64 & 1|63 & 3|61 & 6|58 & 10|54 & 14|50 & \textbf{19|45} & 25|39 & 32|32 & 43|21 & 51|13 \\
        GAMENet & 64 & 1|63 & 1|63 & 1|63 & 1|63 & 1|63 & \textbf{2|62} & 3|61 & 4|60 & 7|57 & 9|55 \\
        COGNet  & 64 & 1|63 & 1|63 & 1|63 & 1|63 & 1|63 & \textbf{1|63} & 1|63 & 1|63 & 2|62 & 3|61 \\
        LAMRec  & 131 & 1|130 & 6|125 & 13|118 & 22|109 & 32|99 & \textbf{43|88} & 56|75 & 73|58 & 94|37 & 109|22 \\
        \addlinespace[3pt]
        \multicolumn{12}{@{}l}{\textit{Modality-aware models}} \\
        \addlinespace[1pt]
        SafeDrug & 64 & 1|63 & 1|63 & 1|63 & 1|63 & 1|63 & \textbf{1|63} & 1|63 & 1|63 & 1|63 & 1|63 \\
        MoleRec  & 64 & 1|63 & 1|63 & 1|63 & 1|63 & 1|63 & \textbf{1|63} & 1|63 & 3|61 & 8|56 & 13|51 \\
        DEPOT    & 64 & 1|63 & 1|63 & 1|63 & 1|63 & 1|63 & \textbf{1|63} & 1|63 & 5|59 & 15|49 & 25|39 \\
        \bottomrule
    \end{tabular*}
\caption{Stage~I decomposition across energy thresholds on MIMIC-III. Cells report retained and residual dimensions as $r\,|\,q-r$, where $q$ is the effective SVD dimension. The shared setting $\tau=0.6$ is highlighted in bold.}
\label{tab:subspace_dimensions}
\end{table*}

\section{Recommendation-Score Perturbation Bound}
\label{score_perturbation_bound}
Let $\mathbf{M}\in\mathbb{R}^{m\times d}$ with $m\geq d$, and consider its thin SVD
\begin{equation}
    \mathbf{M} = \mathbf{U}_M \boldsymbol{\Sigma} \mathbf{V}^\top,
    \quad
    \mathbf{U}_M^\top \mathbf{U}_M = \mathbf{I},
    \quad
    \mathbf{V}^\top \mathbf{V} = \mathbf{I}.
\end{equation}
Following the rank-$r$ partition in Eq.~\eqref{eq:energy_ratio}, write
\begin{equation}
\begin{aligned}
    \mathbf{V} &= [\mathbf{V}_{\mathrm{rel}} \mid \mathbf{V}_{\mathrm{null}}], \\
    \mathbf{U}_M &= [\mathbf{U}_{M,\mathrm{rel}} \mid \mathbf{U}_{M,\mathrm{null}}], \\
    \boldsymbol{\Sigma} &= \operatorname{diag}
    (\boldsymbol{\Sigma}_{\mathrm{rel}},\boldsymbol{\Sigma}_{\mathrm{null}}),
\end{aligned}
\end{equation}
where $\boldsymbol{\Sigma}_{\mathrm{null}}
=\operatorname{diag}(\sigma_{r+1},\ldots,\sigma_d)$ contains the tail singular values; when $r=d$, we use the convention $\sigma_{d+1}=0$.
Unless $\boldsymbol{\Sigma}_{\mathrm{null}}=\mathbf{0}$, $\mathbf{V}_{\mathrm{null}}$ is a residual low-energy subspace rather than the exact algebraic null space of $\mathbf{M}$; we retain the subscript ``null'' for notational consistency.

\begin{theorem}[Recommendation-Score Perturbation Bound]
\label{thm:score_bound}
Assume that recommendation scores are computed by the dot-product readout
$\mathbf{P}=\mathbf{U}\mathbf{M}^{\top}$ (pre-sigmoid logits; predicted probabilities are $\sigma(\mathbf{P})$ row-wise).
Let $\mathbf{C}^{(0)}=\mathbf{U}\mathbf{V}_{\mathrm{null}}$ be the original residual coefficients and let
$\mathbf{C}^{*}=\mathbf{C}^{(0)}+\Delta\mathbf{C}$ be the coefficients after unlearning.
Define $\mathbf{U}_{\mathrm{rel}}=\mathbf{U}\mathbf{V}_{\mathrm{rel}}\mathbf{V}_{\mathrm{rel}}^{\top}$.
For the reconstructed embeddings
$\mathbf{U}^{*}=\mathbf{U}_{\mathrm{rel}}+\mathbf{C}^{*}\mathbf{V}_{\mathrm{null}}^{\top}$,
let $\mathbf{P}^{*}=\mathbf{U}^{*}\mathbf{M}^{\top}$.
The induced logit perturbation satisfies
\begin{equation}
\begin{aligned}
    \|\mathbf{P}^{*}-\mathbf{P}\|_F
    &= \|\Delta\mathbf{C}\boldsymbol{\Sigma}_{\mathrm{null}}\|_F \\
    &\leq \|\Delta\mathbf{C}\|_F \sigma_{r+1} \\
    &\leq \|\Delta\mathbf{C}\|_F
    \sqrt{1-\tau}\,\|\mathbf{M}\|_F .
\end{aligned}
\label{eq:score_perturbation_bound}
\end{equation}
Moreover, because the sigmoid function is $1/4$-Lipschitz,
\begin{equation}
\begin{aligned}
    \|\sigma(\mathbf{P}^{*})-\sigma(\mathbf{P})\|_F
    &\leq \frac{1}{4}\|\mathbf{P}^{*}-\mathbf{P}\|_F \\
    &\leq \frac{1}{4}\|\Delta\mathbf{C}\|_F
    \sqrt{1-\tau}\,\|\mathbf{M}\|_F .
\end{aligned}
\end{equation}
\end{theorem}

\begin{proof}
Because
$\mathbf{U}
=\mathbf{U}_{\mathrm{rel}}
+\mathbf{C}^{(0)}\mathbf{V}_{\mathrm{null}}^\top$,
the embedding change is
$\mathbf{U}^{*}-\mathbf{U}
=\Delta\mathbf{C}\mathbf{V}_{\mathrm{null}}^\top$.
Using the partitioned SVD gives
\begin{equation}
\begin{aligned}
    \mathbf{P}^{*}-\mathbf{P}
    &= (\mathbf{U}^{*}-\mathbf{U})\mathbf{M}^\top \\
    &= \Delta\mathbf{C}\mathbf{V}_{\mathrm{null}}^\top
       \mathbf{V}\boldsymbol{\Sigma}\mathbf{U}_M^\top \\
    &= \Delta\mathbf{C}\boldsymbol{\Sigma}_{\mathrm{null}}
       \mathbf{U}_{M,\mathrm{null}}^\top .
\end{aligned}
\end{equation}
Since $\mathbf{U}_{M,\mathrm{null}}$ has orthonormal columns,
$\|\mathbf{P}^{*}-\mathbf{P}\|_F
=\|\Delta\mathbf{C}\boldsymbol{\Sigma}_{\mathrm{null}}\|_F$.
Submultiplicativity yields
$\|\Delta\mathbf{C}\boldsymbol{\Sigma}_{\mathrm{null}}\|_F
\leq \|\Delta\mathbf{C}\|_F
\|\boldsymbol{\Sigma}_{\mathrm{null}}\|_2
=\|\Delta\mathbf{C}\|_F\sigma_{r+1}$.
Finally, Eq.~\eqref{eq:energy_ratio} implies
$\sum_{j=r+1}^{d}\sigma_j^2
\leq(1-\tau)\sum_{j=1}^{d}\sigma_j^2$,
and therefore
$\sigma_{r+1}
\leq\sqrt{1-\tau}\,\|\mathbf{M}\|_F$.
\end{proof}

The bound makes the scope of the logit-stability mechanism explicit:
the score change is small when the discarded singular values and the residual-subspace update are small.
Exact score invariance is recovered only in the special case
$\boldsymbol{\Sigma}_{\mathrm{null}}=\mathbf{0}$.

\section{Procedure of \method{}}
\label{algorithm}
Algorithm~\ref{alg:muss} consolidates the two stages of \method{} into a single post-training procedure under the shared dot-product scoring adapter (Section~\ref{sec:preliminaries}).
Given pretrained patient embeddings $\mathbf{U}$, drug representations $\mathbf{M}$, and a set of sensitive attributes $\mathcal{A}$, Stage~I identifies a score-relevant subspace via SVD and freezes its contribution, thereby limiting recommendation-score perturbation as characterized in Theorem~\ref{thm:score_bound}.
Stage~II then optimizes residual coefficients $\mathbf{C}$ with the joint HSIC objective in Eq.~\eqref{eq:loss}, reducing multi-attribute inferability in one pass.
The returned embeddings $\mathbf{U}^{*}$ replace $\mathbf{U}$ in the adapter readout without modifying backbone encoders.
Unless otherwise stated, we use $\tau=0.6$, $\gamma=10^{-4}$, $E=500$, and $\eta=0.005$ (Appendix~\ref{implement_exprimental_settings}).

\begin{algorithm}[H]
\caption{\method{}}
\label{alg:muss}
\begin{algorithmic}[1]
    \renewcommand{\algorithmicrequire}{\textbf{Input:}}
    \renewcommand{\algorithmicensure}{\textbf{Output:}}
    \REQUIRE $\mathbf{U} \in \mathbb{R}^{n \times d}$, $\mathbf{M} \in \mathbb{R}^{|\mathcal{M}| \times d}$, attributes $\mathcal{A}$, threshold $\tau$, learning rate $\eta$, epochs $E$.
    \ENSURE Sanitized embeddings $\mathbf{U}^{*}$.
    \STATE \COMMENT{$\mathbf{U}$ and $\mathbf{M}$ are extracted from a fixed pretrained backbone under the dot-product adapter.}

    \STATE \COMMENT{\textbf{Stage I: Representation Decomposition}}
    \STATE Compute SVD $\mathbf{M} = \mathbf{U}_{M} \boldsymbol{\Sigma} \mathbf{V}^{\top}$ and determine rank $r$ via Eq.~\eqref{eq:energy_ratio}.
    \STATE Partition $\mathbf{V} = [\mathbf{V}_{\mathrm{rel}} \mid \mathbf{V}_{\mathrm{null}}]$ and project $\mathbf{U}_{\mathrm{rel}} = \mathbf{U} \mathbf{V}_{\mathrm{rel}} \mathbf{V}_{\mathrm{rel}}^{\top}$.
    
    \STATE \COMMENT{\textbf{Stage II: Joint Defense}}
    \STATE Initialize coefficients $\mathbf{C}^{(0)} = \mathbf{U} \mathbf{V}_{\mathrm{null}}$ and optimize bandwidths $\sigma^{*}$ via Eq.~\eqref{eq:bandwidth}.
    \FOR{$e = 0$ to $E - 1$}
        \STATE Reconstruct $\mathbf{U}^{(e)} = \mathbf{U}_{\mathrm{rel}} + \mathbf{C}^{(e)} \mathbf{V}_{\mathrm{null}}^{\top}$.
        \STATE Compute fused attribute kernel $\mathbf{L}_{\text{total}}$ via Eq.~\eqref{eq:fusion} (Mode: $\texttt{sum}$ or $\texttt{prod}$).
        \STATE Compute $\mathcal{L}_{\text{unlearn}}$ using unbiased estimator Eq.~\eqref{eq:unbiased_hsic}.
        \STATE Update $\mathbf{C}^{(e+1)} = \mathbf{C}^{(e)} - \eta \cdot \nabla_{\mathbf{C}^{(e)}} \mathcal{L}_{\text{unlearn}}$ via Eq.~\eqref{eq:dL_dC}.
    \ENDFOR
    \RETURN $\mathbf{U}^{*} = \mathbf{U}_{\mathrm{rel}} + \mathbf{C}^{(E)} \mathbf{V}_{\mathrm{null}}^{\top}$.
\end{algorithmic}
\end{algorithm}

\paragraph{Implementation notes}
Stage~I requires one SVD of $\mathbf{M}$ and is executed once per backbone.
Stage~II performs $E$ gradient updates on the $(d-r)$-dimensional coefficient matrix $\mathbf{C}$, with each iteration dominated by kernel construction over $n$ patients.
Because all attributes in $\mathcal{A}$ enter a single fused kernel (Eq.~\eqref{eq:fusion}), runtime does not grow linearly with the number of attributes, unlike iterative single-attribute baselines (Table~\ref{tab:running_time}).
The procedure assumes the shared dot-product scoring adapter and leaves backbone parameters fixed; all reported experiments use element-wise product fusion ($\texttt{prod}$), while weighted-sum fusion ($\texttt{sum}$) remains available as an alternative mode in Eq.~\eqref{eq:fusion}.

\end{document}